\pdfoutput=1
\PassOptionsToPackage{table}{xcolor}
\PassOptionsToPackage{capitalise}{cleveref}
\documentclass[single-column]{fairmeta}

\usepackage{amsmath}
\usepackage{amssymb}
\usepackage{booktabs}
\usepackage{multirow}
\usepackage{xcolor}
\usepackage{enumitem}
\usepackage{threeparttable}
\usepackage{array}
\newcolumntype{L}[1]{>{\raggedright\arraybackslash}p{#1}}
\setlist{itemsep=2pt, topsep=2pt, parsep=0pt}

\definecolor{takeawayrule}{HTML}{1C2B33}
\definecolor{takeawaybg}{HTML}{F1F4F7}
\newtcolorbox{takeaway}{enhanced, breakable, colback=takeawaybg, colframe=takeawaybg, boxrule=0pt, arc=2pt,
  left=8pt, right=8pt, top=5pt, bottom=5pt, before skip=8pt, after skip=8pt,
  borderline west={2.2pt}{0pt}{takeawayrule}, fontupper=\small,
  title={\sffamily\bfseries Takeaway}, coltitle=takeawayrule, colbacktitle=takeawaybg, attach title to upper={\enspace}}

\newcommand{\opal}{OPAL}
\newcommand{\default}{Default}
\newcommand{\tuned}{Tuned}
\newcommand{\info}{\mbox{OPAL+Info}}
\newcommand{\replay}{Scaled Replay}
\newcommand{\tstart}{\mbox{OPAL+Info} (tuned start)}
\newcommand{\pizf}{$\pi_{0.5}$}

\input{metaicons.tex}
\NewDocumentCommand{\metaicon}{m}{\makebox[1.45em][l]{\raisebox{-0.17em}{\csname metaicon#1\endcsname}}}
\NewDocumentCommand{\metalink}{m}{\href{https://#1}{#1}}
\newlength{\metalabelwidth}
\AtBeginDocument{\settowidth{\metalabelwidth}{\small{\sffamily\bfseries\metaicon{github}Code:}\ }}
\renewcommand\metadataformat[2][]{{\small\makebox[\metalabelwidth][l]{\sffamily\bfseries #1:}#2}}

\makeatletter
\newcommand{\tr@spaced}[1]{\@tfor\tr@c:=#1\do{\tr@c\kern0.16em}\unkern}
\newcommand{\ps@trfirst}{%
  \renewcommand{\@oddhead}{{\sffamily\bfseries\small\color{metablue}\tr@spaced{TECHNICAL}\hspace{0.55em}\tr@spaced{REPORT}}\hfil}%
  \renewcommand{\@evenhead}{\@oddhead}%
  \renewcommand{\@oddfoot}{\hfil\thepage\hfil}%
  \renewcommand{\@evenfoot}{\@oddfoot}}
\makeatother

\title{\linespread{1}\fontsize{23}{29}\selectfont Can an Optimizer Agent Replace\\ a Learning-Rate Sweep?\par
\vspace{6pt}{\fontsize{14.5}{19}\selectfont\mdseries A Diagnostic Study of Agent-in-the-Loop Optimization\\ for VLA Post-Training\par}\vspace{3pt}}
\hypersetup{pdftitle={Can an Optimizer Agent Replace a Learning-Rate Sweep? A Diagnostic Study of Agent-in-the-Loop Optimization for VLA Post-Training},
  pdfauthor={Zirui Li, Ziwei Liu, Chen Lv}}

\author[1,\dagger]{Zirui Li}
\author[1]{Ziwei Liu}
\author[1]{Chen Lv}

\affiliation[1]{Nanyang Technological University}
\contribution[\dagger]{Project Lead}

\abstract{
Agent-in-the-loop optimizers let a coding agent rewrite the optimizer while a model trains, and have been reported to match or improve on fixed recipes not tuned for the target setting when models are trained from scratch. We ask whether this carries over to vision-language-action (VLA) post-training, where runs are short, the model is pretrained, and the goal is closed-loop task success. We fine-tune \pizf{} with LoRA for 6,000 updates on the four LIBERO suites using the official, unmodified OPAL package, and evaluate every run on the same 500 paired episodes per suite.
Started from a default recipe, OPAL ends 14.8--34.8 points below a learning rate chosen by a single offline sweep on one suite, and giving the agent four additional signals closes the gap only on a seed used to develop them.
A replay locates the cause in the learning-rate magnitude, which these agents keep too small: scaling their final programs to the tuned magnitude reduces their pooled 12.1-point gap over five runs to 0.2 points.
Most of the evidence an agent can act on within a run favors a smaller learning rate, including held-out loss until updates 3,100--4,120 of 6,000.
When the magnitude is supplied, the agent stays close to the tuned schedule ($-1.1$ points in a pooled test fixed in advance) but neither exceeds it nor does better than a fixed replay of an earlier agent's program. LIBERO-10 remains inconclusive.
Our results suggest that, in short post-training runs, the learning-rate magnitude is better found by an offline sweep than by an optimizer agent in the loop.
}

\metadata[\metaicon{calendar}Date]{December 2026}
\metadata[\metaicon{github}Code]{\metalink{github.com/lzrbit/opal-vla-study}}
\metadata[\metaicon{hf}Data]{\metalink{huggingface.co/datasets/lzrbit/opal-vla-study}}

\begin{document}

\maketitle
\thispagestyle{trfirst}

\section{Introduction}
\label{sec:intro}

\begin{figure}[t]
  \centering
  \includegraphics[width=\textwidth]{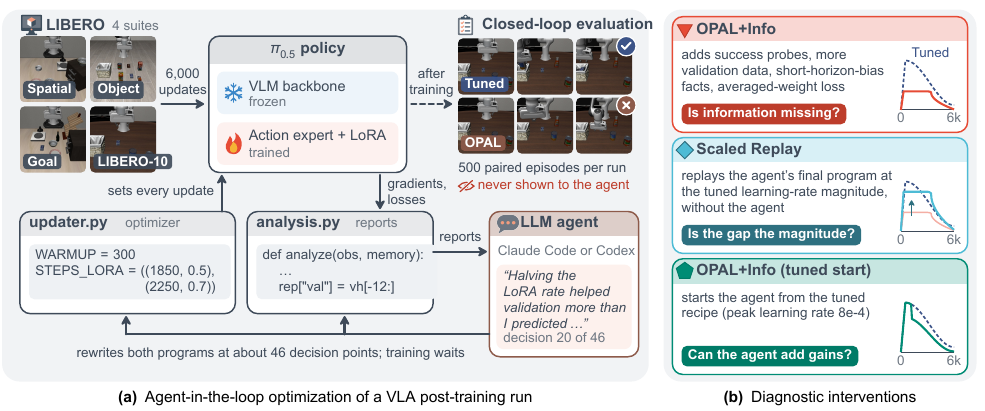}
  \caption{Study overview. (a)~OPAL wraps the optimizer of an ordinary LoRA post-training run of \pizf{} on LIBERO. At about 46 decision points, an LLM agent (Claude Code or Codex) reads the reports of its analysis program and rewrites both programs; training waits for each decision. The code lines and the quoted reasoning are from one run (Spatial seed 1, decision 20 of 46). The agent never sees the closed-loop success rate, which is measured after training on 500 paired episodes per run. Scenes are rendered by the LIBERO simulator; the evaluation frames show one re-simulated LIBERO-10 episode in which \tuned{} succeeds and \opal{} fails from the same initial state. (b)~The three interventions we use to diagnose why \opal{} falls short of a tuned learning rate. Each sparkline shows the learning rate of the largest LoRA group over the 6,000 updates on Spatial seed 1, on a common scale (dashed: \tuned{}).}
  \label{fig:overview}
\end{figure}

Post-training a pretrained vision-language-action (VLA) policy on a new set of tasks is now a routine step in robot learning~\citep{intelligence2025pi05,black2024pi0,kim2024openvla,kim2025oft,li2026alter}. Its outcome depends strongly on the learning rate. In our experiments, the peak learning rate of a standard cosine schedule changes the closed-loop success rate of \pizf{} on LIBERO-Spatial from 21.2\% to 71.4\% (\cref{app:sweep}). The usual remedy is a sweep: train several runs, keep the best. A sweep is expensive, and it has to be repeated whenever the model, data or budget changes.

Agent-in-the-loop optimization offers a different route. OPAL~\citep{bai2026reactive} wraps the optimizer of an ordinary training run and lets a coding agent rewrite it while the model trains. At a few dozen decision points, the agent reads reports on the run and replaces the code that computes each update, including the learning rate, schedule, parameter groups, clipping and averaging. If such an agent could find a good recipe within a single run, it would replace the sweep. On language modeling and image generation trained from scratch, OPAL has been reported to match or improve on fixed recipes that were not tuned for the target setting~\citep{bai2026reactive}.

VLA post-training differs from that setting in three ways. The model is pretrained, so the run adapts a good solution rather than building one. The run is short: a few thousand updates instead of tens of thousands. And the goal is closed-loop task success, which the training loss only partly reflects~\citep{mandlekar2021robomimic}. Whether an optimizer agent still helps under these conditions is an open question, and if it does not, the reason matters for every method that tunes training online.

We study this question in a controlled setting (\cref{fig:overview}). We fine-tune \pizf{}~\citep{intelligence2025pi05} with LoRA~\citep{hu2022lora} on the four LIBERO suites~\citep{liu2023libero} for 6,000 updates, using the official OPAL package without modification. Every configuration is evaluated on the same 500 paired episodes, the key comparisons are repeated across training seeds, and the decision rules for the main tests were written down before their results were known. We compare OPAL against the default recipe and against a learning rate chosen by one offline sweep on a single suite, and then use two kinds of interventions to find the cause of the difference: giving the agent more information, and replaying the agent's own programs with one change. Four findings emerge.

\begin{enumerate}[leftmargin=*, label=\textbf{\arabic*.}]
  \item \textbf{OPAL falls far short of one sweep} (\cref{sec:finding1}). Started from the default recipe, it ends 14.8--34.8 points below the tuned learning rate on all four suites. Adding closed-loop success probes, more validation data, facts about short-horizon bias and the loss of averaged weights (\info{}) closes the gap only on Spatial seed 0, one of the two seeds used to develop these additions; pooled over all five runs, the gap remains 12.1 points.
  \item \textbf{The gap is the learning-rate magnitude} (\cref{sec:finding2}). Averaged over the run, the learning rate of the \opal{} and \info{} agents reaches only 18--58\% of the tuned one. Multiplying their final programs by one constant so that the mean matches the tuned schedule, and replaying them without the agent, reduces the pooled gap from 12.1 points to 0.2 points (decision rule fixed in advance).
  \item \textbf{Mid-run evidence points away from the magnitude} (\cref{sec:finding3}). In validation loss, the benefit of a large learning rate appears late: at update 2,000, the tuned run has the higher validation loss on all four suites, and it drops below the default run for good only between updates 3,100 and 4,120. Success probes on current weights can reward early annealing, and 250-update counterfactual branches flag learning rates that are too high, but ones that are too low only at the start of the run. This is an instance of the short-horizon bias of~\citet{wu2018shorthorizon}, appearing in an agent's decisions.
  \item \textbf{Given the magnitude, the agent stays close to the tuned schedule but does not exceed it} (\cref{sec:finding4}). Started from the tuned recipe, \info{} passes the no-harm test fixed in advance ($-1.1$ points pooled over three runs; $-1.2$ over all five, with a run-level 95\% interval of $[-7.5, +5.1]$), and its online adjustments do no better than a fixed replay of an earlier program. Single-seed gains of about 5 points on Object did not replicate on new seeds. LIBERO-10 remains inconclusive.
\end{enumerate}

Our contributions are:
\begin{itemize}[leftmargin=*]
  \item An independent, controlled evaluation of an agent-in-the-loop optimizer outside the regime it was validated in: post-training a pretrained VLA, judged by closed-loop success, with paired evaluation, training-seed replication and decision rules fixed in advance.
  \item A causal decomposition by program replay and ablation, showing that, pooled over five runs, nearly all of the gap to a tuned schedule comes from the learning-rate magnitude, while the agents' other decisions are roughly neutral on average.
  \item A diagnosis of why the agent does not find the magnitude: in this regime, most of the evidence it can act on mid-run favors smaller learning rates until late in training, and the signals we added did not remove the bias.
  \item Practical lessons for VLA post-training and for evaluating agentic or learned optimizers: one sweep on one suite transferred to the other suites; supplying the magnitude brings the agent close to the tuned schedule but yields no replicable gain; and single-seed differences of about 5 points should not be trusted without replication.
\end{itemize}

The scope is deliberately narrow: one policy, one benchmark in simulation, LoRA, and 6,000 updates. We do not claim that agent-in-the-loop optimization fails in general. We claim that, in this regime, the quantity that matters most is one that the mid-run evidence available to the agent does not reliably reveal.

\section{Background and Related Work}
\label{sec:background}

\subsection{Agent-in-the-loop optimization with OPAL}
\label{sec:opal}

OPAL~\citep{bai2026reactive} replaces the fixed update rule of a training run with code written by an LLM agent. The package wraps a PyTorch optimizer. The agent maintains two programs: an \emph{optimizer program} (\texttt{updater.py}) that turns gradients and optimizer state into parameter updates, and therefore sets learning rates, schedules, parameter groups, clipping and averaging; and an \emph{analysis program} (\texttt{analysis.py}) that computes the diagnostics reported back to it. At each decision point, the agent receives a report with the training-loss history, the outputs of its analysis program, and any held-out losses logged since the last decision, and it may keep or rewrite either program. By default there are about 50 decision points, a fifth of them in the first 5\% of training, and the whole run is one continuous conversation with the agent. Training pauses while the agent decides. The agent never sees the metric that the run is ultimately judged by.

The published evaluation covers language modeling and image generation trained from scratch, mostly with one run per setting, and compares OPAL against fixed recipes that were not tuned for the target setting~\citep{bai2026reactive}. Its authors list short runs of finely tuned recipes as a case in which the gains of OPAL shrink. Three features of our setting fall outside that evaluation: the model is pretrained and adapted with LoRA, the run is short, and the target is closed-loop success in simulation rather than a loss.

\subsection{Related work}

\textbf{LLMs and agents for hyperparameters and training.}
LLMs have been used as hyperparameter optimizers that propose configurations from the results of previous trials~\citep{zhang2023llmhpo}, and to guide Bayesian optimization~\citep{liu2024llambo}. Machine-learning engineering agents edit and rerun whole training pipelines across many trials~\citep{jiang2025aide,chan2025mlebench,lu2024aiscientist}. These methods search across runs. OPAL instead acts inside a single run, which removes the need for repeated runs but forces the agent to decide on partial evidence. Our study measures what that constraint costs.

\textbf{Learning from closed-loop outcomes.}
Several recent methods use closed-loop outcomes, not training losses alone, to improve trained robot and driving policies. LLM agents edit the weights of trained policies directly and test each edit in budgeted closed-loop rollouts, to repair a driving policy~\citep{li2026drivesurgeon} or to keep a LoRA-fine-tuned \pizf{} policy from forgetting earlier tasks~\citep{li2026alter}. What the agent observes matters: when \pizf{} learned four LIBERO-Spatial tasks in sequence, a coding agent limited to training telemetry produced weight patches that lowered the loss without completing a single new-task episode, whereas an agent given counterfactual probes, each re-running closed-loop rollouts with one factor changed, found the phase of manipulation at which each old task was forgotten~\citep{li2026pace}. In driving, closed-loop experience is used to train the router, agent and self-scheduler of a mixture-of-transformers driving model~\citep{huang2026agentmot}, and execution records are used to revise driving skills and their coordination while the model weights stay fixed~\citep{huang2026rosedrive}. The agent in OPAL instead rewrites the optimizer of a single training run. By default it reads only losses and its own diagnostics; the success probes we add in \cref{sec:info} report the closed-loop success of the current policy, but the agent never tests a candidate change in closed loop before applying it.

\textbf{Online adaptation of the learning rate.}
Population-based training adapts hyperparameters by copying and perturbing members of a population during training~\citep{jaderberg2017pbt}. Hypergradient descent adapts the learning rate from the gradient of the next-step loss~\citep{baydin2018hypergradient}; learned step-size controllers and reinforcement-learning schedulers learn a policy for the same decision~\citep{daniel2016stepsize,xu2017rllr}; and learned optimizers replace the update rule altogether~\citep{andrychowicz2016learning,metz2022velo}. \citet{wu2018shorthorizon} showed that, on stochastic and ill-conditioned problems, meta-optimizing the learning rate over a short horizon is biased toward learning rates that are too small and decay too quickly, because the short-term loss rewards the noise reduction of a smaller step. Our results show the same bias in an LLM agent that chooses the learning rate from mid-run evidence.

\textbf{Schedules, annealing and weight averaging.}
Cosine schedules~\citep{loshchilov2017sgdr} and constant-then-decay schedules~\citep{hu2024minicpm,hagele2024scaling} make the benefit of a large learning rate visible mostly after the learning rate is reduced. Averaging iterates~\citep{polyak1992averaging,izmailov2018swa,sanyal2023lawa} and schedule-free methods~\citep{defazio2024schedulefree} obtain part of that benefit without annealing. Both points matter here: they explain why a large learning rate looks worse during most of a run, and why the loss of averaged weights is a more faithful mid-run signal than the loss of current weights (\cref{sec:finding3}).

\textbf{Comparing optimizers fairly.}
Conclusions about optimizers depend on how well the baselines are tuned~\citep{choi2019empirical,sivaprasad2020optimizer,schmidt2021descending,dahl2023algoperf}, and small differences between learning methods are often within seed-to-seed variation~\citep{henderson2018matters,agarwal2021precipice}. In VLA post-training, a benchmark built on human takeovers matches the number of actor updates across methods, includes continued training on the existing demonstrations as a control, and starts every evaluation from the same restored failure states~\citep{li2026failpointx}. We therefore compare against a tuned learning rate as well as the default one, evaluate on paired episodes, and replicate the decisive comparisons on new training seeds.

\textbf{Post-training VLA policies.}
VLA policies such as $\pi_0$~\citep{black2024pi0}, \pizf{}~\citep{intelligence2025pi05} and OpenVLA~\citep{kim2024openvla} are fine-tuned on task demonstrations, often with LoRA~\citep{hu2022lora}, and evaluated by closed-loop success on benchmarks such as LIBERO~\citep{liu2023libero}. Policies built on pretrained video models, such as world action models~\citep{li2026geoalign}, are likewise trained on demonstrations and evaluated by closed-loop success on LIBERO. Fine-tuning recipes are typically chosen by hand or by small sweeps~\citep{kim2025oft}. In imitation learning, the offline validation loss is known to be an unreliable guide to closed-loop success~\citep{mandlekar2021robomimic}, and for driving planners updated after deployment, open-loop error can rank an update above the deployed model while every closed-loop score ranks it below~\citep{li2026continualdrive}. This is one reason an optimizer agent that sees only losses may be misled. Proxies for closed-loop tests are hard to validate as well: learned world models used to evaluate policies are validated mainly by whether they rank policies as closed-loop tests do~\citep{li2026wmsurvey}. We are not aware of an independent evaluation of agent-in-the-loop optimization for robot policies.

\section{Experimental Setup}
\label{sec:setup}

\subsection{Policy, data and fine-tuning}

\textbf{Policy.} We fine-tune \pizf{}~\citep{intelligence2025pi05} from the \texttt{pi05\_base} checkpoint of openpi~\citep{openpi2025}, converted to the LeRobot format~\citep{cadene2024lerobot}. The vision-language model is frozen. LoRA~\citep{hu2022lora} with rank 32, $\alpha$ equal to the rank and no dropout is applied to the attention and feed-forward projections of the action expert; the action input and output projections and the time-embedding projections are trained at full rank. This gives about 16.0M trainable parameters. The policy is trained with its flow-matching loss~\citep{lipman2023flow} on chunks of 10 actions and executes 5 actions before replanning.

\textbf{Fine-tuning recipe.} Every run performs 6,000 updates with batch size 16 and bf16 autocast. The starting optimizer is AdamW~\citep{loshchilov2019adamw} with $\beta = (0.9, 0.95)$, $\epsilon = 10^{-8}$, weight decay 0.01 and global gradient-norm clipping at 1.0. The schedule warms up linearly for 500 updates and then follows a cosine decay to 0.1 times the peak~\citep{loshchilov2017sgdr}. The default peak learning rate is $10^{-4}$.

\textbf{Data.} We use the four LIBERO suites~\citep{liu2023libero}, each with 10 tasks: Spatial, Object, Goal and LIBERO-10 (long-horizon tasks). The converted demonstration sets contain 432, 454, 428 and 379 demonstrations. Two complete demonstrations per task (data seed 0) are held out for validation, so validation frames never come from training trajectories. The validation loss is computed on a fixed set of frames with fixed noise: 256 frames in the code used for Default, Tuned and OPAL, and 2,048 frames in the code used for \info{}. Losses from the two codes are never compared with each other.

\subsection{Compared methods}

\Cref{tab:arms} lists the methods. Two choices deserve comment.

\textbf{The tuned learning rate is chosen once, on one suite.} The selection rule, written down before the runs on the other suites, is the peak learning rate with the lowest final validation loss on Spatial seed 0. The grid was extended twice when the selected peak lay at its upper edge, and ended with six peaks from $5\times10^{-5}$ to $1.6\times10^{-3}$. On this grid, $8\times10^{-4}$ has the lowest final validation loss (0.1986; $4\times10^{-4}$ is close at 0.1995) and also the highest success rate (71.4\%, against 65.0\% at $1.6\times10^{-3}$ and 64.6\% at $4\times10^{-4}$; \cref{app:sweep}). The selection was not fully blind to success: we moved the LIBERO-10 baseline from $4\times10^{-4}$ to $8\times10^{-4}$ after seeing the success rate of the $8\times10^{-4}$ run on Spatial, before its validation loss had entered the selection and before the $1.6\times10^{-3}$ run existed. The rule applied to the final grid selects the same peak. The same peak is used unchanged on Object, Goal and LIBERO-10. It is therefore a cheap, transferred baseline, not an optimum for each suite.

\textbf{OPAL is used as released.} We use the official package (version 0.3.10) without modification and with its default decision schedule, which gave 46--47 decisions per run. The OPAL methods start from the Default recipe. The agent is Claude Opus 5.5 (effort high) on Spatial, Object and LIBERO-10. On Goal it is gpt-6-astra (effort xhigh) through the Codex backend of the package, which is experimental; we enlarged the Codex context window through its configuration file, outside the package, to prevent context compaction during the run. \info{} lost its agent twice on Goal and has no valid result there (\cref{app:interrupted}).

\begin{figure}[t]
  \centering
  \includegraphics[width=\textwidth]{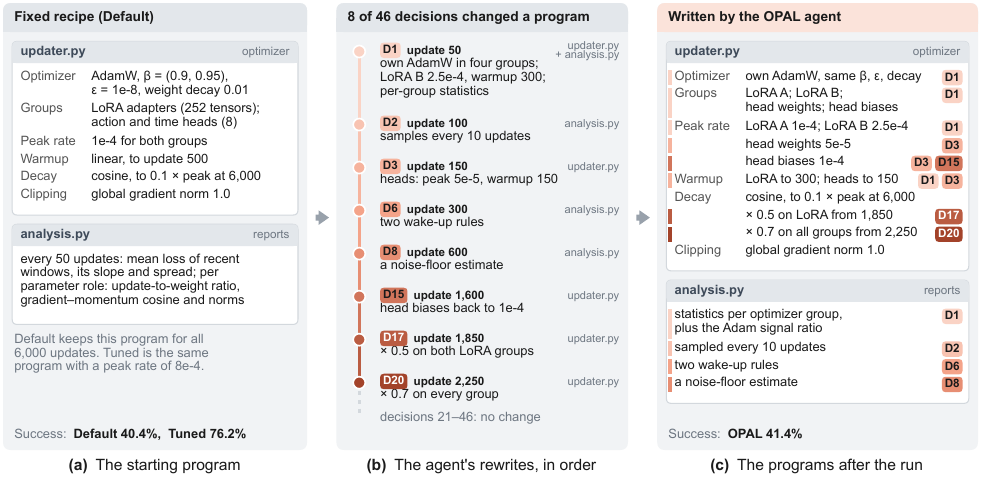}
  \caption{How one agent rewrote its programs during a run, read from left to right (\opal{}, Spatial seed 1; success rates are for the same seed). (a)~The fixed recipe that every run starts from, as the starting \texttt{updater.py} and \texttt{analysis.py}. (b)~The 8 of 46 decisions that changed a program, in order, each with the update from which the change took effect and the file it changed. (c)~The two programs at the end of the run, summarized line by line from their source; each changed line is tagged with the decisions that wrote it (D$k$: decision $k$). A decision has the same color in (b) and (c), from light (early) to dark (late).}
  \label{fig:programs}
\end{figure}

\textbf{What the agent writes.} At each decision the agent reads a report and may rewrite two programs: \texttt{updater.py}, which turns the averaged gradients into parameter updates, and \texttt{analysis.py}, which computes the report for its next decision. Both start as the fixed recipe above. \Cref{fig:programs} follows the \opal{} agent on Spatial seed 1 through the 8 of its 46 decisions that changed a program. That agent split the parameters into four groups with their own rates, raised the peak rate of the LoRA $B$ matrices to $2.5\times10^{-4}$ and shortened the warm-up, halved the rate of the action and time heads (later restoring it for their biases), and cut the LoRA learning rates by half at update 1,850 and every learning rate by another factor of 0.7 at update 2,250. It rewrote its analysis program four times. \Cref{fig:decisions} follows the same run over time.

\begin{table}[t]
\centering
\caption{Methods compared in the study. Every method uses the same model, data, 6,000 updates and evaluation; only the optimizer program differs. Internal run names (M1, M3, B2b) are kept for traceability.}
\label{tab:arms}
\small
\setlength{\tabcolsep}{5pt}
\begin{tabular}{@{}L{3.6cm}L{8.3cm}L{3.4cm}@{}}
\toprule
Method & Optimizer program & Question it answers \\
\midrule
\default{} & Fixed cosine schedule, peak $10^{-4}$. & Reference recipe. \\
\tuned{} & Fixed cosine schedule, peak $8\times10^{-4}$, selected on Spatial seed 0 by final validation loss and transferred unchanged. & What one sweep buys. \\
\opal{} & Official OPAL 0.3.10, unmodified, started from \default{}. & The method as released. \\
\info{} & \opal{} plus four additions to what the agent sees (S1--S4, \cref{sec:info}). & Is information missing? \\
\replay{} & The final learning-rate program of an \info{} run, multiplied by one constant so that its mean learning rate equals \tuned{}'s, replayed without an agent. & Is the gap the magnitude? \\
\tstart{} & \info{} started from the \tuned{} recipe. & Can the agent add gains once the magnitude is known? \\
\midrule
\multicolumn{3}{@{}l}{\textit{Further methods reported in the appendix}} \\
\info{}+Branch (M1, M3) & \info{} plus counterfactual learning-rate branches (\cref{app:branch}). & Do counterfactuals help? \\
+Fact (B2b) & \tstart{}, told that $8\times10^{-4}$ was the best peak of the sweep (LIBERO-10 only). & Does stating the answer help? \\
Program ablations & Replays of an \opal{} program with single decisions removed (\cref{app:ablation}). & Which decision costs most? \\
\bottomrule
\end{tabular}
\end{table}

\subsection{What the agent sees: the \info{} additions}
\label{sec:info}

By default, the agent sees training losses, its own diagnostics and held-out flow-matching losses at irregular times about every 250 updates. \info{} adds four signals. All of them are reported through the package's own logging interface; none prescribes a learning rate or reveals the sweep.

\begin{itemize}[leftmargin=*]
  \item \textbf{S1, closed-loop success probes.} The current policy is rolled out on 8 initial states per task (80 episodes) from update 750 and then every 500 updates (LIBERO-10: from 2,000, every 1,000). Probe states are generated separately and rejected if they lie within $10^{-3}$ of any evaluation state, so probes never use evaluation episodes.
  \item \textbf{S2, more validation data.} The validation set grows from 256 to 2,048 frames drawn from the same held-out demonstrations.
  \item \textbf{S3, facts.} The prompt explains that the loss drops right after the learning rate is lowered because update noise falls, that this drop need not predict a better final loss or success, that the same caution applies to the success probes, and how constant-then-decay schedules behave. It also explains which modules are pretrained. The full text of S3 and S4 is given in \cref{app:prompts}.
  \item \textbf{S4, loss of averaged weights.} An exponential moving average of the trainable parameters (time constant 250 updates) is evaluated on the same validation frames at every validation and reported next to the loss of the current weights.
\end{itemize}

These additions were developed by iterating on Spatial seed 0 and LIBERO-10 seed 0; results on those two seeds, and replays of programs from them, are in-sample and marked with $\dagger$. The code was then frozen and applied to Spatial seeds 1--2 and to Object.

\subsection{Scaled Replay}
\label{sec:replay-def}

\replay{} separates the magnitude of the learning rate from everything else the agent decided. We take the final optimizer program of an \info{} run, which fixes the learning-rate trajectory of every parameter group, its averaging and its other settings, and multiply all of its learning rates by one constant. Here and below, the \emph{LoRA learning rate} at an update is the highest learning rate among the LoRA parameter groups, since the agents may split the LoRA parameters into several groups. The constant is chosen so that the mean LoRA learning rate over the 6,000 updates equals that of \tuned{}: 1.723, 2.119 and 2.157 on Spatial seeds 0--2, 3.75 on Object and 2.127 on LIBERO-10. The scaled program then runs without an agent. The eight replays reach 0.9997--1.0009 times the mean LoRA learning rate of \tuned{}. On Spatial, each seed replays the \info{} program of the same seed; on Object and LIBERO-10, the seed-0 program is replayed on the new seeds.

\subsection{Evaluation and statistics}
\label{sec:eval}

The primary endpoint is the closed-loop success rate after 6,000 updates on 50 fixed initial states for each of the 10 tasks, 500 episodes per suite (evaluation seed 1000). All methods use the same initial states, so episodes are paired by task, initial state and training seed. Checkpoints at updates 2,000 and 4,000 are evaluated on 20 states per task. For a single run we report the success rate with a 95\% Wilson interval~\citep{wilson1927}, at most $\pm$4.4 points. For a paired comparison we report the difference in points with a normal-approximation 95\% interval for paired proportions and an exact two-sided sign test on the discordant episodes, which is McNemar's exact test~\citep{mcnemar1947}. When runs are pooled, the episode-level interval is accompanied by a $t$ interval over the per-run differences, which reflects variation across training runs. Re-evaluating three checkpoints, two of them with a different number of parallel environments, moved their success rates by 0.6--2.2 points, none significantly (\cref{app:evalnoise}); differences of that size between single runs are within the noise of the evaluation.

\subsection{Decision rules fixed in advance}
\label{sec:prereg}

The tests that carry the main conclusions were specified before their results were known, with the comparison, the pooling and the decision threshold written down (\cref{tab:prereg}). The rules were recorded in our working notes, not in a public registry. Other pooled comparisons, such as the five-run gap between \info{} and \tuned{} or the pool of all eight replays, were computed afterwards; we label them as exploratory where they serve as evidence.

\begin{table}[t]
\centering
\caption{Tests whose decision rule was written down before their results were known, and their outcomes. Differences are success-rate points against the same-seed \tuned{} run unless stated; $p$: exact sign test on pooled episodes.}
\label{tab:prereg}
\small
\setlength{\tabcolsep}{4pt}
\begin{tabular}{@{}L{3.3cm}L{5.8cm}L{4.0cm}L{2.2cm}@{}}
\toprule
Test & Rule & Outcome & Verdict \\
\midrule
\info{}+Branch (M3), LIBERO-10 s0 & Success $\geq 30\%$. & 28.2\%. & Not met. \\
\replay{}, 5 runs & Pooled difference $\geq -2$ and not significant $\Rightarrow$ the magnitude is the main cause. Any run significantly above \tuned{} $\Rightarrow$ the agent's other decisions add value. & $-0.2$ points, $p = 0.87$. Object s0: $+5.2$, $p = 0.008$. & Met. Met on Object s0; not replicated (below). \\
\tstart{}, 3 runs & Pooled difference $\geq -2$ and not significant $\Rightarrow$ no harm. & $-1.1$ points, $p = 0.43$. & Met. \\
\quad mechanism check & Mean LoRA learning rate $\geq 80\%$ of \tuned{}'s in every run. & Spatial s1: 74\%. & Not met. \\
+Fact (B2b), LIBERO-10 s0 & Against \tuned{}: $\geq -2$ and not significant $\Rightarrow$ no harm; significantly lower $\Rightarrow$ harm. Task 7 back to about 20/50 $\Rightarrow$ the LoRA $A$ and action-input learning rates explain the gap. & $-3.6$, $p = 0.16$ ($+4.4$ vs.\ \tstart{}, $p = 0.059$). Task 7: 12/50. & Inconclusive; task-7 explanation not supported. \\
Object gains, new seeds & The s0 gains of \tstart{} ($+5.8$) and \replay{} ($+5.2$) replicate if s1 and s2 pooled are significantly above \tuned{}. & \tstart{}: $-1.4$ $[-4.2, +1.4]$, $p = 0.37$; \replay{}: $+0.5$ $[-2.2, +3.2]$, $p = 0.77$. & Not replicated. \\
LIBERO-10, rule 1 & On task 7, \tuned{} s0 scored 28/50 and every other LIBERO-10 run at most 12/50. \tuned{} s1 on task 7: $\geq 20/50$ $\Rightarrow$ the gap is a property of the recipe; $\leq 14/50$ $\Rightarrow$ s0 was mostly chance. & 15/50. & Inconclusive. \\
LIBERO-10, rule 2 & \replay{} on the new seed s1: $\geq -2$ and not significant $\Rightarrow$ the gap did not replicate; significantly lower $\Rightarrow$ it did. & $-2.4$ $[-7.0, +2.2]$, $p = 0.35$. & Inconclusive. \\
\bottomrule
\end{tabular}
\end{table}

\section{Finding 1: OPAL Falls Far Short of One Sweep}
\label{sec:finding1}

% Generated by figures/gen_table2_main.py from data/u6000_episodes.json -- edit the script, not this file.
\begin{table}[t]
\centering
\caption{Closed-loop success rate (\%) after 6,000 updates in three comparisons, each with the same-seed \tuned{} run as reference. Each cell is one training run evaluated on the same 500 paired episodes (10 tasks $\times$ 50 fixed initial states); 95\% Wilson half-widths are at most 4.4 points. \default{} and \opal{} were also run on Spatial seeds 3 and 4: \default{} 41.8 and 32.4, \opal{} 36.0 and 46.2 (five-seed means 36.7 and 45.3). $^\dagger$In-sample: \info{} was developed on this seed, or the replayed program comes from it. $^\ddagger$The \opal{} agent on Goal is gpt-6-astra; all others are Claude Opus 5.5. $^\S$The \info{} run on Goal lost its agent at decision 34 of 46 and is not reported (\cref{app:interrupted}).}
\label{tab:main}
\small
\setlength{\tabcolsep}{4pt}
\begin{tabular*}{0.74\textwidth}{@{\extracolsep{\fill}}lcccccc@{}}
\toprule
 & \multicolumn{3}{c}{Spatial} & Object & LIBERO-10 & Goal \\
\cmidrule(lr){2-4}
Method & s0 & s1 & s2 & s0 & s0 & s0 \\
\midrule
Default & 32.2 & 40.4 & 36.6 & 52.2 & 17.0 & 55.6 \\
OPAL & 45.6 & 41.4 & 57.4 & 64.4 & 17.8 & 56.4$^\ddagger$ \\
OPAL+Info & 71.2$^\dagger$ & 63.0 & 56.4 & 66.0 & 21.2$^\dagger$ & $^\S$ \\
Tuned & 71.4 & 76.2 & 72.2 & 80.0 & 38.6 & 73.0 \\
\bottomrule
\end{tabular*}\par\vspace{2pt}
\textbf{(a)}~Starting from the default learning rate\par\vspace{6pt}
\begin{tabular*}{0.74\textwidth}{@{\extracolsep{\fill}}lcccccccc@{}}
\toprule
 & \multicolumn{3}{c}{Spatial} & \multicolumn{3}{c}{Object} & \multicolumn{2}{c}{LIBERO-10} \\
\cmidrule(lr){2-4}\cmidrule(lr){5-7}\cmidrule(lr){8-9}
Method & s0 & s1 & s2 & s0 & s1 & s2 & s0 & s1 \\
\midrule
Tuned & 71.4 & 76.2 & 72.2 & 80.0 & 80.4 & 82.8 & 38.6 & 36.0 \\
Scaled Replay & 72.0$^\dagger$ & 74.2 & 73.8 & 85.2 & 81.6 & 82.6 & 32.2$^\dagger$ & 33.6$^\dagger$ \\
\bottomrule
\end{tabular*}\par\vspace{2pt}
\textbf{(b)}~Scaled Replay, at the tuned magnitude\par\vspace{6pt}
\begin{tabular*}{0.74\textwidth}{@{\extracolsep{\fill}}lccccc@{}}
\toprule
 & Spatial & \multicolumn{3}{c}{Object} & LIBERO-10 \\
\cmidrule(lr){3-5}
Method & s1 & s0 & s1 & s2 & s0 \\
\midrule
Tuned & 76.2 & 80.0 & 80.4 & 82.8 & 38.6 \\
OPAL+Info (tuned start) & 75.2 & 85.8 & 80.8 & 79.6 & 30.6$^\dagger$ \\
\bottomrule
\end{tabular*}\par\vspace{2pt}
\textbf{(c)}~OPAL+Info started at the tuned magnitude
\end{table}

\begin{figure}[t]
  \centering
  \includegraphics[width=\textwidth]{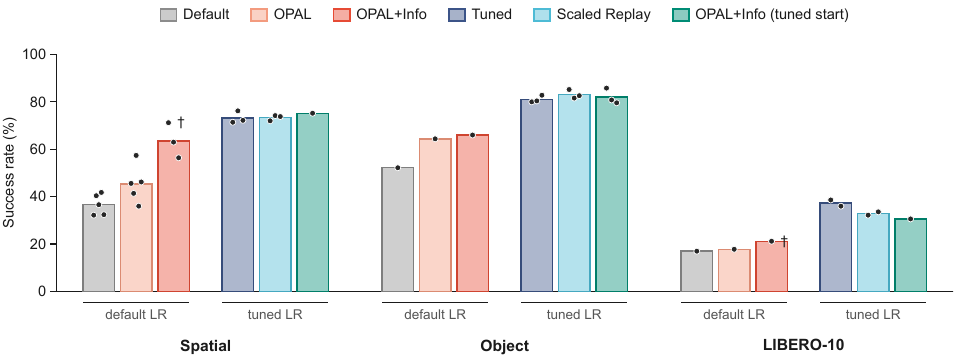}
  \caption{Closed-loop success rate after 6,000 updates on Spatial, Object and LIBERO-10. Each dot is one training seed evaluated on the same 500 episodes; bars show the seed mean. In each suite, the left three methods start from the default learning rate (\default{} keeps it; \opal{} and \info{} may change it), and the right three use the magnitude chosen by one offline sweep on Spatial. $\dagger$: seed on which \info{} was developed. Per-run 95\% intervals are at most $\pm$4.4 points. All values, including those on Goal, are in \cref{tab:main}.}
  \label{fig:success}
\end{figure}

\begin{figure}[t]
  \centering
  \includegraphics[width=\textwidth]{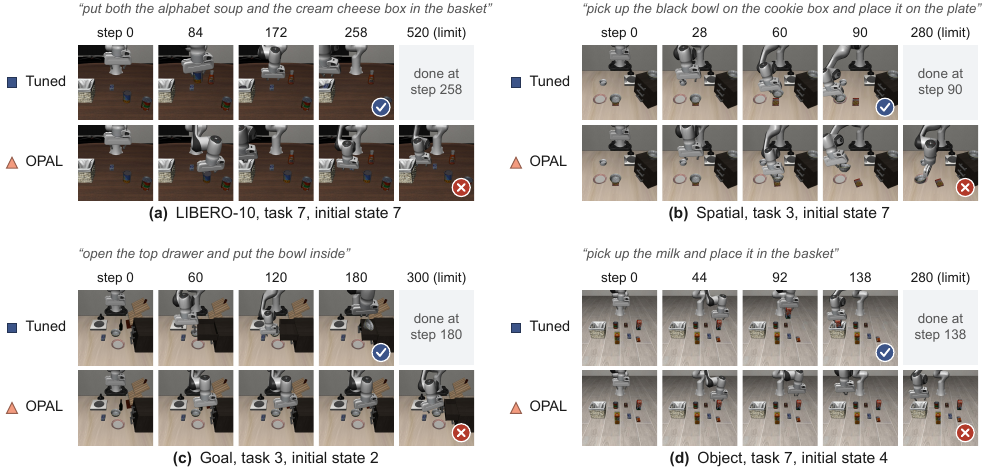}
  \caption{Closed-loop episodes of \tuned{} and \opal{} from the same initial state, one task per suite (seed~0). Each row shows the agent-view camera at four steps from 0 to $T$, the step at which \tuned{} completed the task, and at the last step of \opal{}'s episode, which ran to the step limit without success. The episodes are re-simulated with the final adapters and the seeds of the evaluation. Single outcomes are sensitive to small numerical differences on the GPU: a rerun ended as in the recorded evaluation in 10 to 24 of the 25 episodes of each run (\cref{app:evalnoise}), and we show only episodes whose rerun ended as recorded for both runs. The episodes illustrate the gap; the evidence for it is the success rates in \cref{tab:main}.}
  \label{fig:rollouts}
\end{figure}

\Cref{tab:main} gives the success rate of every run, and \cref{fig:success} plots the runs on Spatial, Object and LIBERO-10. Started from the default recipe, \opal{} ends far below \tuned{} on every suite: by 25.8, 34.8 and 14.8 points on Spatial seeds 0--2, by 15.6 points on Object, by 20.8 on LIBERO-10 and by 16.6 on Goal (each $p < 10^{-4}$). \Cref{fig:rollouts} shows one episode per suite from the same initial state. \tuned{} completes each task, while the policy trained by \opal{} goes to the basket without the object it reached for (LIBERO-10 and Object), leaves the bowl at the edge of the plate (Spatial), or opens the drawer too late to finish (Goal).

\textbf{\opal{} recovers only part of the distance from \default{} to \tuned{}.} On Spatial, \opal{} beats \default{} by 13.4, 1.0, 20.8, $-5.8$ and 13.8 points over five seeds, a mean of $+8.6$ points with a run-level 95\% interval of $[-4.7, +22.0]$. On seeds 0--2, where \tuned{} was also run, the distance between \default{} and \tuned{} is 35.6--39.2 points, and the agent closes 34\%, 3\% and 58\% of it. On Object it gains 12.2 points ($p < 10^{-4}$), against 27.8 for \tuned{}. On LIBERO-10 and Goal it gains 0.8 points each ($p = 0.72$ and $0.80$), against 21.6 and 17.4 for \tuned{}.

\textbf{More information closes the gap only on one development seed.} \info{} improves on \opal{} by 25.6 and 21.6 points on Spatial seeds 0 and 1, but not on seed 2 ($-1.0$, $p = 0.71$), Object ($+1.6$, $p = 0.42$) or LIBERO-10 ($+3.4$, $p = 0.064$). Against \tuned{}, it is level only on Spatial seed 0 ($-0.2$ points), one of the two seeds on which the additions were developed. On the other development seed, LIBERO-10 seed 0, and on the three runs outside development, it is 13.2--17.4 points lower. Pooled over all five runs, the gap is 12.1 points ($[-14.2, -10.1]$, $p < 10^{-4}$; run-level interval $[-20.6, -3.6]$; exploratory).

\textbf{Counterfactual branches do not close it either.} Two further variants also showed the agent short counterfactual branches at several learning-rate multiples (\cref{app:branch}). M1 reached 52.0\% on Spatial seed 1, 11.0 points below \info{} on the same seed ($p < 10^{-4}$), and 24.0\% on LIBERO-10, 14.6 points below \tuned{}. M3, which allowed multiples up to $\times 8$, reached 28.2\% on LIBERO-10: 7.0 points above \info{} ($p = 1.9\times10^{-4}$) but below the 30\% fixed in advance and 10.4 points below \tuned{}.

\textbf{The tuned magnitude transfers.} The learning rate selected on Spatial seed 0 beats \default{} by 35.6--39.2 points on all three Spatial seeds and by 17.4--27.8 points on the three other suites (\cref{tab:main}). One sweep on one suite was enough to find a magnitude that the agent did not find on any suite.

\begin{takeaway}
In LoRA post-training of \pizf{} on LIBERO, \opal{} started from the default recipe falls 14.8--34.8 points short of a learning rate chosen by one offline sweep. Four additional signals close the gap only on Spatial seed 0, where they were developed, and two variants that also show the agent counterfactual branches do not close it.
\end{takeaway}

\section{Finding 2: The Gap Is the Learning-Rate Magnitude}
\label{sec:finding2}

\begin{figure}[t]
  \centering
  \includegraphics[width=\textwidth]{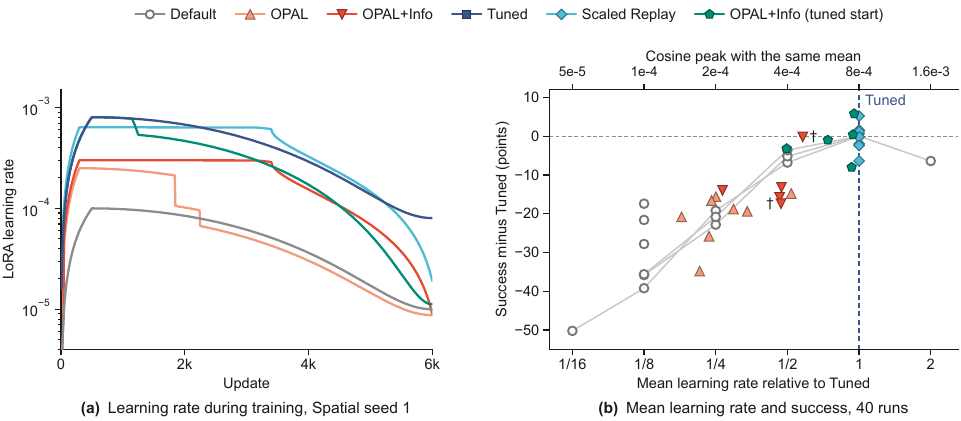}
  \caption{Success rises with the mean learning rate up to the tuned magnitude, and \opal{} and \info{} stay well below it. (a)~LoRA learning rate (the highest among the LoRA groups) on Spatial seed 1, the only Spatial seed with all six methods. \tstart{} follows \tuned{} until its first visible change at update 1,160. (b)~Each of 40 runs: its mean learning rate over the 6,000 updates, relative to the \tuned{} run on the same seed, against its success rate minus that run's. Hollow circles are fixed cosine schedules with peaks from $5\times10^{-5}$ to $1.6\times10^{-3}$; gray lines join the Spatial sweep of each seed, and the three circles off the lines at $1/8$ are \default{} on Object, LIBERO-10 and Goal. The top axis gives the cosine peak with the same mean. \tuned{} is where the two dashed lines cross, at $(1, 0)$; \replay{} lies on the vertical one by construction. The \opal{} points include two Spatial seed-0 runs started at $2\times10^{-4}$ and $4\times10^{-4}$. $\dagger$: development seed of \info{}.}
  \label{fig:lr}
\end{figure}

\subsection{The agents keep the learning rate small}

\Cref{fig:lr}a shows a typical run. The agents do raise the learning rate, but they stop well short of the tuned magnitude and start cutting it again well before the end of the run. Averaged over the 6,000 updates, the LoRA learning rate reaches 18--52\% of \tuned{}'s in the eight \opal{} runs and 27--58\% in the five \info{} runs (\cref{fig:lr}b). The branch variants of \cref{app:branch} came closer on LIBERO-10 (M1 47\%, M3 77\%) and still ended 14.6 and 10.4 points below \tuned{}. Started from $2\times10^{-4}$ or $4\times10^{-4}$ instead of the default, \opal{} averaged 34\% and 30\% of \tuned{}'s mean. The run started at $4\times10^{-4}$ thus ended with less learning rate than the fixed $4\times10^{-4}$ schedule (50\%) and 12.0 points below its success rate ($p < 10^{-4}$); the run started at $2\times10^{-4}$ ended level with the fixed $2\times10^{-4}$ schedule ($-0.2$ points).

\begin{figure}[t]
  \centering
  \includegraphics[width=\textwidth]{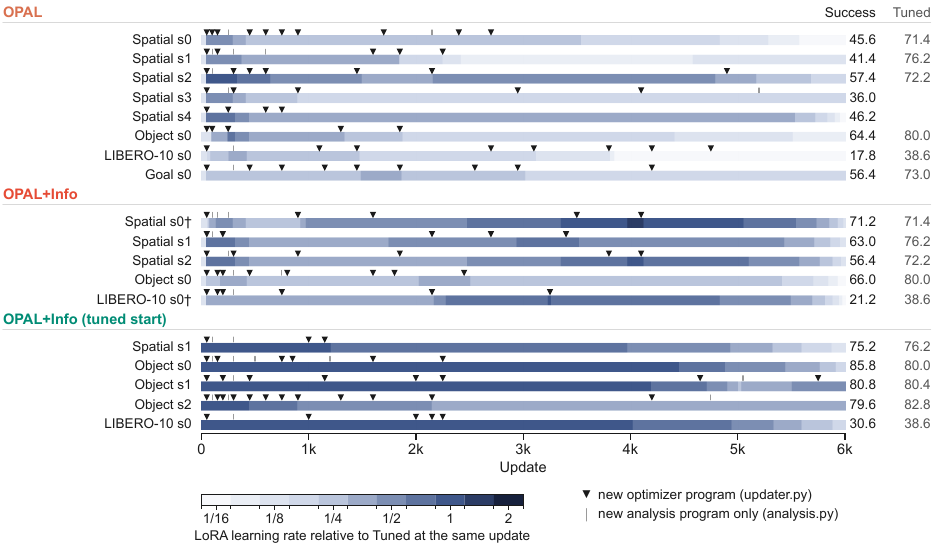}
  \caption{Every agent run keeps the LoRA learning rate below the tuned magnitude for most of training. Each strip is one run of \opal{}, \info{} or \tstart{}; its color gives the LoRA learning rate (the highest among the LoRA groups, logged every 10 updates) relative to \tuned{}'s at the same update, in half-octave bands centered on the labeled values. Triangles mark decisions at which the agent installed a new optimizer program; gray ticks mark decisions that changed only its analysis program. Right: success rate (\%) of the run and, on seeds 0--2, of the same-seed \tuned{} run. $\dagger$: development seed of \info{}.}
  \label{fig:agentlr}
\end{figure}

\Cref{fig:agentlr} shows the same quantity over time for all 18 runs of the three agent methods. The agents rewrote their optimizer program 3--12 times per run (median 6), half of these changes within the first 1,000 updates. In seven of the eight \opal{} runs, the LoRA learning rate stayed below half of \tuned{}'s at every logged update after warm-up; in the eighth (Spatial seed 2), at 58\% of them. Started from the tuned recipe, the \tstart{} agents kept \tuned{}'s rate for 600 to 3,800 updates and then lowered it. All 18 runs ended the 6,000 updates at no more than half of \tuned{}'s final learning rate.

Across the 40 runs, success rises with the mean learning rate up to the tuned magnitude, and the agent runs lie close to the fixed schedules with the same mean (\cref{fig:lr}b). The magnitude does not explain every run, though. Against the fixed $4\times10^{-4}$ schedule, whose mean is about half of \tuned{}'s and close to that of \info{}, \info{} is 6.6 points higher on Spatial seed 0 and 8.0 and 12.2 points lower on seeds 1 and 2. The agents' other decisions help on some seeds and hurt on others.

\subsection{Scaled Replay removes the gap}

\begin{figure}[t]
  \centering
  \includegraphics[width=0.72\textwidth]{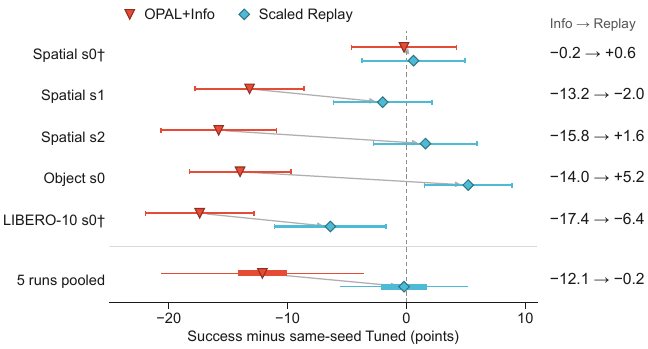}
  \caption{Scaling the agent's learning-rate program to the tuned magnitude removes the gap. For each run, the paired difference in success rate from the same-seed \tuned{} run, for \info{} and for \replay{}: the final \info{} program with all learning rates multiplied by one constant, so that its mean LoRA learning rate equals \tuned{}'s, replayed with no agent. Whiskers: 95\% intervals over 500 paired episodes. Pooled row: thick, over the 2,500 pooled episodes; thin, $t$ interval over the five runs. The right column lists both differences. Pooled, \replay{} is $-0.2$ points from \tuned{} ($[-2.1, +1.7]$, $p = 0.87$; comparison and decision rule fixed before the runs). $\dagger$: development seed of \info{}.}
  \label{fig:replay}
\end{figure}

If the magnitude is what the agents get wrong, correcting only the magnitude should remove the gap. \replay{} does exactly that (\cref{sec:replay-def}): it keeps everything in an \info{} agent's final program, including the shape of its schedule, the ratios between parameter groups, its clipping and its averaging, and scales all learning rates by one constant.

Under the rule fixed in advance, the five replays are level with \tuned{}: 67.5\% against 67.7\% pooled, a difference of $-0.2$ points ($[-2.1, +1.7]$, $p = 0.87$; \cref{fig:replay}). The same programs without the correction, run online by the agent, were 12.1 points below. Run by run, the differences from \tuned{} are $+0.6$, $-2.0$ and $+1.6$ on Spatial, $+5.2$ on Object and $-6.4$ on LIBERO-10, with a run-level interval of $[-5.6, +5.2]$. LIBERO-10 is the one suite where the replay remains clearly below \tuned{}; we return to it in \cref{sec:finding4}.

\textbf{Replays are not identical to online runs.} Running an agent's final program from update 0 without the agent does not reproduce the online run exactly, because the online run used earlier programs at the start and because training on GPUs is not bit-reproducible across runs. For four original \opal{} programs replayed without scaling, the replay scored 10.2, 4.8, 1.8 and 0.4 points below its online run (mean $-4.3$). We did not replay the unscaled \info{} programs, so the comparison between \replay{} and the online \info{} runs mixes the magnitude correction with this replay difference. The replay difference, where measured, never favored the replay, so it cannot account for the 11.9-point gain; the decisive comparison is the one fixed in advance, \replay{} against \tuned{}.

\subsection{Which decisions cost the original OPAL its success}

\begin{table}[t]
\centering
\caption{Program ablation on Spatial seed 0. The final program of the \opal{} run started at $4\times10^{-4}$ is replayed without the agent, with one decision removed at a time (cumulative). $\Delta$: paired difference from the row above; $p$: exact sign test.}
\label{tab:ablation}
\small
\begin{tabular}{@{}lccc@{}}
\toprule
Program & Success (\%) & $\Delta$ (points) & $p$ \\
\midrule
\opal{} run started at $4\times10^{-4}$ (online, with agent) & 52.6 & & \\
Final program, replayed as is & 52.2 & $-0.4$ & 0.92 \\
\quad without the three mid-run learning-rate cuts & 65.0 & $+12.8$ & $<10^{-4}$ \\
\quad and with the action-head learning rate restored & 68.8 & $+3.8$ & 0.096 \\
\quad and without the agent's weight averaging & 60.8 & $-8.0$ & $<10^{-4}$ \\
\midrule
Fixed cosine schedule, peak $4\times10^{-4}$ & 64.6 & & \\
\tuned{} (peak $8\times10^{-4}$) & 71.4 & & \\
\bottomrule
\end{tabular}
\end{table}

\Cref{tab:ablation} takes one original \opal{} program apart (details in \cref{app:ablation}). Removing the three learning-rate cuts that the agent made in the middle of the run recovers 12.8 points; restoring the learning rate of the action heads, which the agent had lowered, adds 3.8 points (not significant, $p = 0.096$); and the weight averaging that the agent introduced was worth 8.0 points. The largest single loss is the learning-rate cuts. On LIBERO-10, removing \opal{}'s cuts gains only 3.0 points ($p = 0.096$): there the cuts lowered the mean LoRA learning rate by only about a quarter, and the program, whose LoRA peak never exceeded $2\times10^{-4}$, stayed far below the tuned magnitude with or without them. In an earlier development run of \info{} (Spatial seed 0, signals S1--S3 only), removing the decision we suspected most, a cut of the action-head learning rate at decision 15, changed success by $+1.0$ point ($p = 0.68$). These two comparisons are against the online run rather than an unchanged replay, so they also contain the replay difference described above.

\begin{takeaway}
On average over the run, the \opal{} and \info{} agents set the learning rate to 18--58\% of the tuned magnitude. Scaling their own final programs to the tuned magnitude, with every other decision kept, brings them level with \tuned{} ($-0.2$ points over five runs). Apart from the magnitude, their decisions are roughly neutral: some help (weight averaging), some hurt (mid-run cuts), and their net effect varies from seed to seed.
\end{takeaway}

\section{Finding 3: Mid-Run Evidence Points Away from the Right Magnitude}
\label{sec:finding3}

\begin{figure}[t]
  \centering
  \includegraphics[width=\textwidth]{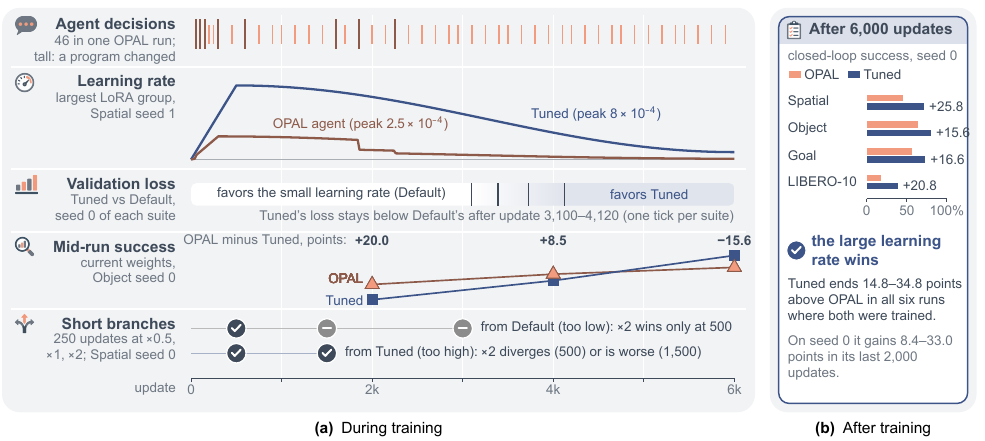}
  \caption{Why mid-run evidence favors a small learning rate. (a)~During training, on a common update axis. From the top: the 46 decision points of the \opal{} run on Spatial seed 1 (tall: the 8 that changed a program) and its logged learning rate against \tuned{}'s; the update from which \tuned{}'s validation loss stays below \default{}'s, one tick per suite (seed 0; \cref{fig:signals}a); success of the current weights on Object seed 0, where \opal{}, whose learning rate was less than a fifth of \tuned{}'s by update 2,000, leads \tuned{} at updates 2,000 and 4,000 and trails it at the end (20 initial states per task mid-run, 50 at the end); and 250-update branches from \default{} and \tuned{} on Spatial seed 0 (\cref{tab:branch}; check: $\times 2$ is better than $\times 1$ from \default{}, or worse from \tuned{}; dash: the three multiples lie within 0.001). (b)~Closed-loop success after 6,000 updates, seed 0. Much of the benefit of the large learning rate appears late, after the agent has made most of its decisions.}
  \label{fig:mechanism}
\end{figure}

\Cref{sec:finding2} showed what the agents get wrong. This section asks why a capable agent, given more signals than the package provides, still keeps the learning rate small. Our answer is that most of the evidence it can act on within one run favors the smaller learning rate until late in training (\cref{fig:mechanism}).

\subsection{Much of the benefit of the magnitude appears late}

\begin{figure}[t]
  \centering
  \includegraphics[width=\textwidth]{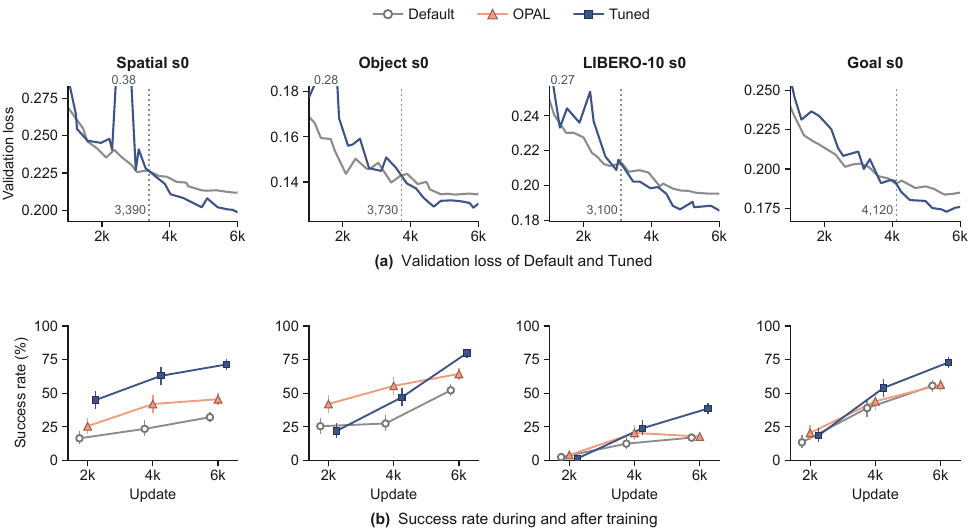}
  \caption{Validation loss favors the smaller learning rate until late in the run; mid-run success clearly does so only on Object. Seed 0 of each suite. (a)~Validation loss of \default{} (cosine peak $10^{-4}$) and \tuned{} ($8\times10^{-4}$) with the same data order and 256 validation frames, from update 1,000 (earlier values are far higher). Numbers at the top edge give spikes beyond the axis; dotted lines mark the update from which \tuned{}'s loss stays below \default{}'s. At update 2,000, \tuned{}'s loss is higher on every suite; it falls below \default{}'s for good only between updates 3,100 (LIBERO-10) and 4,120 (Goal). (b)~Success rate of \default{}, \opal{} and \tuned{} at updates 2,000 and 4,000 (20 episodes per task) and 6,000 (50 per task), with 95\% Wilson intervals; markers are offset horizontally.}
  \label{fig:signals}
\end{figure}

The tuned run keeps improving until the end. Between updates 4,000 and 6,000, while its learning rate decays, \tuned{} gains 33.0 points of success on Object, 19.0 on Goal, 14.6 on LIBERO-10 and 8.4 on Spatial (\cref{fig:signals}b; mid-run checkpoints use 20 initial states per task instead of 50). When its advantage over \default{} becomes visible depends on the suite and on the signal. In success rate, \tuned{} already leads \default{} by 28.5 points at update 2,000 on Spatial, but trails it on Object ($-3.5$) and LIBERO-10 ($-1.0$) and leads by only 5.0 on Goal; on Object and LIBERO-10, 30\% and 47\% of the final gap appear only after update 4,000. In validation loss, the advantage appears late on all four suites (\cref{sec:valloss}). On most suites, then, an agent that decides during the run has to commit to a magnitude before its benefit is visible. The agent is not unaware of this pattern: S3 states it explicitly. The question is what evidence it can act on.

\subsection{The validation loss favors the smaller learning rate until late}
\label{sec:valloss}

With the same data order and the same validation frames, the validation loss of \tuned{} is higher than that of \default{} at update 2,000 on every suite, by 0.007--0.017 (\cref{fig:signals}a). It falls below \default{}'s for good only at update 3,100 on LIBERO-10, 3,390 on Spatial, 3,730 on Object and 4,120 on Goal (linear interpolation between about 25 validations per run), and ends 0.004--0.013 lower. From update 600 until these crossings, \tuned{}'s loss is the higher one at 41 of 48 validations, and the seven exceptions are small (at most 0.006). Only before update 600, during and just after warm-up, does the larger learning rate mostly give the lower loss (9 of 11 validations), which is consistent with the agents raising the learning rate early (\cref{sec:finding2}). An idealized agent that could run both complete trajectories in parallel and compare them by validation loss would therefore prefer the small learning rate for most of the first half of the run; an agent that sees only its own trajectory, and must infer from local changes in the loss, has even less to go on.

\begin{figure}[t]
  \centering
  \includegraphics[width=\textwidth]{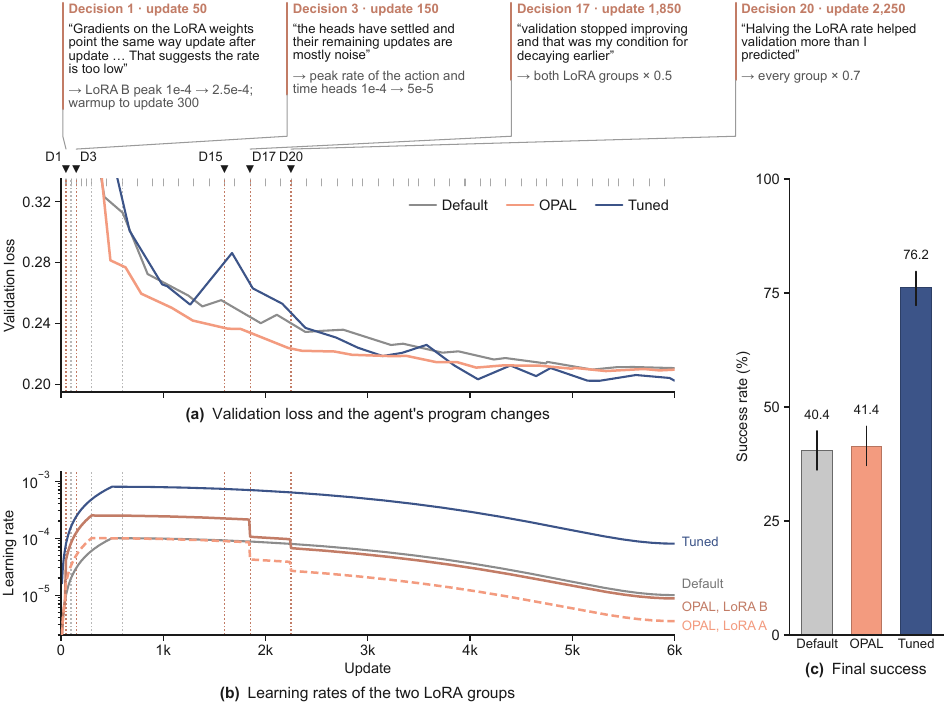}
  \caption{One \opal{} run, decision by decision (Spatial seed 1). Top: the agent's stated reasons at four of its five changes to the optimizer program, quoted from its replies (shortened where marked by an ellipsis), and what it changed. (a)~Validation loss of the run, of \default{} and of \tuned{} (256 frames); the first validations, before update 400, lie above the plotted range. Short gray ticks at the top mark the 46 decision points; triangles and colored dotted lines mark new optimizer programs (D15 doubled the rate of the head biases), and gray dotted lines new analysis programs only. (b)~Learning rates of the run's two LoRA groups and the LoRA learning rate of \default{} and \tuned{}. (c)~Success rate at update 6,000 over 500 episodes, with 95\% Wilson intervals.}
  \label{fig:decisions}
\end{figure}

\Cref{fig:decisions} shows what this evidence looks like from inside one run. At its first decision, the \opal{} agent on Spatial seed 1 read consistent LoRA gradients as a sign that the learning rate was too low and raised it, but only for the LoRA $B$ matrices and only by a factor of 2.5. Its validation loss was then lower than \tuned{}'s at each of its 14 validations up to update 3,673, and higher at all 10 after it. At update 1,850, after two flat validations, the agent halved the LoRA learning rates; the next validation was 0.0125 lower, more than it had predicted, and it cut every learning rate by another factor of 0.7. By the signal it acted on, each cut was a success. The run ended with a validation loss 0.007 above \tuned{}'s and a success rate of 41.4\%, against 76.2\% for \tuned{} and 40.4\% for \default{}.

\subsection{Success probes can reward early annealing}

The success rate of the current weights is a mixed signal. On Object, \opal{} leads \tuned{} at update 2,000 (42.0\% against 22.0\%) and at update 4,000 (55.5\% against 47.0\%), and trails it at the end (64.4\% against 80.0\%); \info{} also leads at update 2,000 (30.5\% against 22.0\%). On Spatial, by contrast, \tuned{} leads from update 2,000, and mid-run success already ranks the methods as at the end; on LIBERO-10 and Goal, \opal{} and \tuned{} are within 3 points of each other at update 2,000 before \tuned{} pulls ahead (\cref{fig:signals}b). Mid-run success thus reveals the final ranking on some suites and reverses it on others.

What the probe tends to reward is lowering the learning rate. Cutting the learning rate reduces the noise in the current weights, which can raise their success rate right away, whether or not the cut is good for the final result. The \info{} agent on Object made this inference explicitly. At decision 8 (update 600), it moved to a constant peak followed by a decay from update 4,000, together with a rule to bring the decay forward whenever the averaged reading was more than 0.01 below the current reading, which it read as a sign that noise dominated. Following its rule, it moved the decay start to 3,500, 3,000 and finally 2,450. In its closing summary, it noted that the probe success had risen from 17.5\% to 46\% and then 65\% after the decay began while the validation loss barely moved, and concluded that it might have been better to decay even earlier. That run ended 14.0 points below \tuned{}.

\subsection{Short counterfactual branches detect too high, too low only early}

\begin{table}[t]
\centering
\caption{Counterfactual branch test. From a checkpoint of a fixed schedule, three branches of 250 updates run with the learning rate multiplied by 0.5, 1 and 2, on the same batches and noise; each entry is the validation loss of averaged weights at the end of the branch (2,048 frames; lower is better). The correct direction is known from the sweep: from \default{}, larger multiples are better; from \tuned{}, $\times 2$ is worse. Best multiple in bold.}
\label{tab:branch}
\small
\begin{tabular}{@{}llcccl@{}}
\toprule
Schedule & Branch point & $\times 0.5$ & $\times 1$ & $\times 2$ & Reading \\
\midrule
\default{} & update 500 & 0.2943 & 0.2904 & \textbf{0.2871} & raise: correct \\
\default{} & update 1,500 & 0.2365 & \textbf{0.2360} & 0.2368 & flat: misses ``too low'' \\
\default{} & update 3,000 & 0.2192 & 0.2185 & \textbf{0.2185} & flat (0.0007 range) \\
\tuned{} & update 500 & \textbf{0.2576} & 0.2688 & 1.0015 & $\times 2$ diverges; prefers $\times 0.5$ \\
\tuned{} & update 1,500 & 0.2242 & \textbf{0.2241} & 0.2328 & $\times 2$ worse: correct \\
\bottomrule
\end{tabular}
\end{table}

The obvious remedy for misleading local evidence is a counterfactual: try a different learning rate for a while and compare. We tested whether such counterfactuals reveal the magnitude before giving them to an agent. From checkpoints of \default{} and \tuned{}, we ran three 250-update branches at 0.5, 1 and 2 times the current learning rate and compared them by the validation loss of averaged weights, the most faithful signal we found (\cref{tab:branch}). After the branches, the saved state is restored and the main run continues unaffected.

The branches detect a learning rate that is too high: from \tuned{}, doubling the learning rate diverges at update 500 and is clearly worse at update 1,500. They detect a learning rate that is too low only at update 500, where $\times 2$ beats $\times 1$ by 0.003 and $\times 0.5$ by 0.007; from update 1,500 on, the three multiples of \default{} are within 0.001 of each other. And at update 500, the branches from \tuned{} prefer halving its learning rate, the wrong direction. Larger steps do not help: from \default{} at update 500, a branch at $\times 4$ was marginally better than $\times 2$ (0.2862 against 0.2871), but a branch at $\times 8$, which corresponds to the tuned magnitude, diverged (0.4731, with the training loss peaking at 1.68), and still did so with a 100-update warm-up inside the branch (\cref{app:branch}). An agent that climbs step by step must therefore make several moves, each of which looks risky and none of which looks clearly rewarding.

This asymmetry is an instance of the short-horizon bias described by~\citet{wu2018shorthorizon}. Over a short horizon, the cost of a large learning rate (spikes, noise, divergence) is visible and its benefit is not. The agents in \cref{sec:finding1} that received these branches (M1, M3) raised the learning rate earlier than \info{} but still ended 10.4--14.6 points below \tuned{} on LIBERO-10.

\subsection{Harmless spikes look like danger}

Large learning rates also produce transient spikes that look alarming and turn out to be harmless. \tuned{} on Spatial seed 2 reached a validation loss of 1.09 at update 439, more than three times its value 200 updates later, and still ended at 72.2\%. The fixed $4\times10^{-4}$ run on the same seed spiked to 0.42 at update 624 and ended at 68.6\%; the $1.6\times10^{-3}$ run on seed 0 exceeded a validation loss of 1 four times between updates 900 and 2,100, up to 2.23, and still reached 65.0\%. In the decision logs we read, the agents treated spikes, negative cosines between the gradient and the momentum, fluctuating probe results and gaps between averaged and current readings as signs that the learning rate was too high. For example, the \info{} agent on Spatial seed 2 read a negative gradient--momentum cosine at the peak as oscillation and lowered the learning rate of one LoRA group from $1.5\times10^{-4}$ to $10^{-4}$. We found few readings that the agents took as evidence that the learning rate was too low. We have not counted these systematically; this part of the evidence is qualitative.

\subsection{A faithful signal exists, but not as an online decision rule}

One signal does rank trajectories correctly: the validation loss of averaged weights. We replayed the \tuned{} schedule and the original \opal{} program on LIBERO-10 up to update 4,000 with both readings logged. At all 11 validations from update 507 to 3,779, the averaged-weight loss was lower for \tuned{} (by 0.0019--0.0060), matching the final success rates of 38.6\% against 17.8\%; the current-weight loss ranked them the other way every time. The success rate shows the same effect: at update 4,000 of the \info{} run on Spatial seed 0, the averaged weights succeeded on 53.0\% of the 200 mid-run evaluation episodes, against 45.5\% for the current weights ($p = 0.07$). Averaging approximates annealing~\citep{polyak1992averaging,izmailov2018swa,sanyal2023lawa,hagele2024scaling}, which is why it removes the bias of the current-weight readings.

This signal was given to the agent as S4, and it did not fix the magnitude. A likely reason is that a correct ranking needs two trajectories to rank. An agent inside one run sees one trajectory; to compare magnitudes, it needs counterfactuals, and the only counterfactuals it can afford mid-run are short, which brings back the asymmetry above. Adding information therefore helps on some seeds (S1--S4 on Spatial seeds 0 and 1) without making the agent reliably raise the learning rate (\cref{sec:finding1}).

\begin{takeaway}
In this regime, most of the evidence an agent can act on within one run favors a smaller learning rate: the validation loss until updates 3,100--4,120 of 6,000, success probes of current weights whenever the learning rate is cut, and short branches after the first few hundred updates. Signals that rank complete trajectories correctly exist, but an agent inside one run has only its own trajectory and short counterfactuals. The agents acted on the local evidence and kept the learning rate small; stating the relevant facts in the prompt (S3) did not change this.
\end{takeaway}

\section{Finding 4: Given the Magnitude, the Agent Adds No Replicable Gain}
\label{sec:finding4}

If the agent does not find the magnitude but the magnitude is cheap to find offline, the natural division of labor is to sweep once and let the agent refine the rest of the program online. This section tests that division. \tstart{} runs \info{} from the \tuned{} recipe; we ask whether it does harm, whether it adds gains, and whether its online control is better than a fixed program.

\begin{figure}[t]
  \centering
  \includegraphics[width=\textwidth]{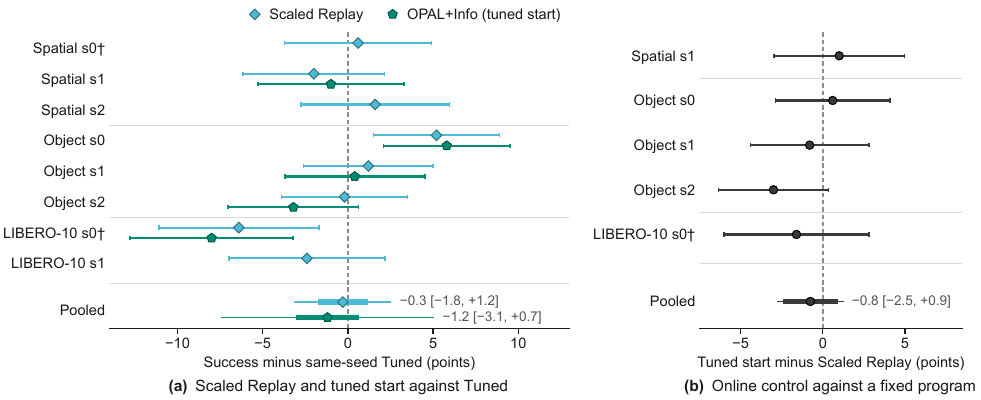}
  \caption{Once the magnitude is given, online control adds no replicable gain. (a)~Paired difference in success rate from the same-seed \tuned{} run, for \replay{} (\cref{sec:replay-def}) and for \tstart{}. (b)~\tstart{} minus \replay{} on the same seed: the value of online control over a fixed, scaled program. Whiskers: 95\% intervals over 500 paired episodes. Pooled rows: thick, over the pooled episodes; thin, $t$ interval over runs. Pooled, \tstart{} is $-1.2$ points from \tuned{} ($[-3.1, +0.7]$, five runs) and $-0.8$ points from \replay{} ($[-2.5, +0.9]$, five pairs). Fixed in advance (\cref{tab:prereg}): the three-run test of \tstart{} against \tuned{}, the replication test on Object seeds 1--2 and the LIBERO-10 replay on seed 1. The five-run pools in (a) and (b) and the pool of all eight replays are exploratory. $\dagger$: development seed of \info{}. On Object and LIBERO-10, every replay uses the seed-0 program.}
  \label{fig:given}
\end{figure}

\textbf{No harm when pooled, and no pooled gain.} The test fixed in advance on the first three runs (Spatial seed 1, Object seed 0, LIBERO-10 seed 0) met its no-harm criterion: $-1.1$ points pooled ($p = 0.43$; \cref{tab:prereg}). The pool hides one significant loss, 8.0 points on LIBERO-10 seed 0 ($p = 0.001$), which we discuss below. Adding the two later Object seeds, which were run for the replication test below, the five runs pool to $-1.2$ points ($[-3.1, +0.7]$, $p = 0.22$; run-level interval $[-7.5, +5.1]$; exploratory; \cref{fig:given}a). Without LIBERO-10, the four remaining runs pool to $+0.5$ points ($[-1.5, +2.5]$; exploratory). No pooled comparison shows a gain that we can distinguish from zero; the one significant single-run gain is discussed next.

\textbf{The one gain did not replicate.} On Object seed 0, \tstart{} beat \tuned{} by 5.8 points ($p = 0.003$), and so did the replay of the Object \info{} program, by 5.2 points ($p = 0.008$). Before running more seeds, we required both gains to replicate: seeds 1 and 2, pooled, had to be significantly above \tuned{}. On seeds 1 and 2, \tstart{} scored $+0.4$ and $-3.2$, and the replay $+1.2$ and $-0.2$ (pooled: $-1.4$, $p = 0.37$, and $+0.5$, $p = 0.77$). Pooled over the three seeds, the gains shrink to $+1.0$ points for \tstart{} ($[-1.3, +3.3]$) and $+2.1$ for the replay ($[-0.1, +4.2]$). Two different programs gaining more than 5 points on the same seed, and neither gaining on the others, suggests that seed 0 of Object happened to favor this kind of program. The baseline was stable (\tuned{} scored 80.0\%, 80.4\% and 82.8\% on the three seeds), yet single tasks differed by up to 9 of 50 episodes between its seeds. With seed 0 alone, we would have reported a gain from online optimization.

\textbf{Online control is no better than a fixed program.} The comparison in \cref{fig:given}b isolates what the agent adds by watching the run, over a fixed program derived from an earlier agent. On the same seeds, \tstart{} is $-0.8$ points from \replay{} ($[-2.5, +0.9]$, $p = 0.40$; run-level interval $[-2.8, +1.3]$; exploratory). On Object, where both methods were run on three seeds, the difference is $-1.1$ points ($[-3.1, +0.9]$).

\textbf{The agent still lowers parts of the learning rate.} Started from \tuned{}, the agents kept the mean LoRA learning rate at 93--95\% of \tuned{}'s in three runs, but at 74\% on Spatial seed 1, failing the mechanism check fixed in advance (\cref{tab:prereg}), and at 50\% on Object seed 2, the lowest of the three Object results ($-3.2$ points). Within their first three decisions (by update 150), all three original runs lowered the learning rate of the time-embedding projections to 0.125--0.25 of the starting value; in their first decision, two of them also lowered the action heads, and the LIBERO-10 run lowered the LoRA $A$ matrices to a quarter, in line with the common prior that pretrained weights need small steps. The agents did not know that the uniform $8\times10^{-4}$ was the outcome of a sweep.

\textbf{Telling the agent where the recipe came from.} +Fact adds one statement to the facts on LIBERO-10 seed 0: the starting recipe was selected by sweeping its peak on Spatial seed 0, with the same model and training length, and $8\times10^{-4}$ gave the highest success among the six peaks. With this statement, the agent kept the LoRA groups and the action input projection at the starting magnitude for the whole run (on average 1.03 times \tuned{}'s learning rate) and lowered the action output and time-embedding projections less than \tstart{} did. +Fact reached 35.0\%: 3.6 points below \tuned{} ($p = 0.16$) and 4.4 points above \tstart{} on the same seed ($p = 0.059$). The rule fixed in advance did not cover a result between $-2$ points and significance, so we record it as inconclusive. Stating the recipe's origin made the agent keep more of it, but did not produce a gain.

\textbf{LIBERO-10 is inconclusive, and one task explains why.} LIBERO-10 is the only suite on which runs that hold the tuned magnitude still fall clearly below \tuned{}: the replay by 6.4 points and \tstart{} by 8.0 on seed 0. Most of this gap sits on one task (per-task counts in \cref{app:l10}). \tuned{} seed 0 solved task 7 in 28 of 50 episodes, while every LIBERO-10 run of the other methods, from \default{} to +Fact, solved it in at most 12. Without task 7 (a cut we made after seeing the results), \tstart{}, \replay{} and +Fact are 5.3 ($p = 0.045$), 3.1 and 0.4 points below \tuned{}. We fixed a rule before training a second \tuned{} seed: at least 20 of 50 on task 7 would make the advantage a property of the recipe, at most 14 would make it mostly chance. The second seed solved task 7 in 15 of 50, between the two thresholds. The two \tuned{} seeds score the same 36.7\% on the other nine tasks, although their counts on these tasks differ by 4.9 episodes on average and by up to 13 (task 0: 14 against 1). On the new seed, the replay is 2.4 points below \tuned{} ($[-7.0, +2.2]$, $p = 0.35$). LIBERO-10 therefore neither confirms nor rules out a property of the tuned recipe that the agent programs lack; more seeds are needed.

\begin{takeaway}
Started from the tuned magnitude, \info{} passes the pooled no-harm test fixed in advance ($-1.1$ points over three runs), although it lost 8.0 points on LIBERO-10 seed 0. It adds no gain that replicated on further seeds, and its online control is no better than a fixed replay of an earlier agent's scaled program ($-0.8$ points; exploratory).
\end{takeaway}

\section{Discussion}
\label{sec:discussion}

\textbf{When might an agent in the loop help?} Our results do not show that optimizer agents are useless; they show that, in our short post-training runs from a pretrained policy, the decision that mattered most was one that the agent, deciding online, was poorly placed to make. The argument in \cref{sec:finding3} suggests the conditions under which the balance changes. An agent should do better when runs are long enough for the effect of a decision to show before the next one is due; when the recipe is far from good in a direction that mid-run signals reveal consistently, such as instability, divergence or clipping; and when the objective is the training or validation loss itself, so that the signal the agent reads is the one it is judged on. Training from scratch, as in the published evaluation of OPAL~\citep{bai2026reactive}, is closer to these conditions than our setting is: runs are longer, untuned recipes leave more to gain, and the loss is a more direct proxy for the goal. The OPAL authors already note that its gains shrink for short runs of tuned recipes; our study measures how large this limitation is in VLA post-training and identifies its cause.

\textbf{The bias need not be specific to language-model agents.} Other controllers that set the learning-rate magnitude from mid-run signals would face the same evidence, although we did not test them. Hypergradient methods follow the short-term derivative of the loss~\citep{baydin2018hypergradient}; population-based training copies the members that currently perform best~\citep{jaderberg2017pbt}; and schedules meta-learned over short horizons are biased toward small learning rates~\citep{wu2018shorthorizon}. To the extent that they rely on the validation loss of the current weights, the signals we measured would have pointed them toward the smaller learning rate for most of the first half of our runs. A controller that is to find the magnitude needs a signal that predicts the outcome after annealing: for example, a branch that anneals quickly before it is evaluated, or a learned predictor of the final result from the trajectory so far. Our counterfactual branches measured the averaged weights after 250 updates and were not enough (\cref{tab:branch}). Branches that anneal, at a cost that an agent could afford mid-run, are the experiment we would run next.

\textbf{Implications for VLA post-training practice.} Three practical observations follow from our runs. First, one sweep of the peak learning rate on one suite gained 35.6--39.2 points over the default on that suite and transferred to the other three, where it gained 17.4--27.8 points; a sweep is cheap compared with the cost of a wrong magnitude. Second, the final validation loss of fully annealed runs selected the peak with the highest success on Spatial, although it did not order every peak correctly ($1.6\times10^{-3}$ had a worse final loss than $2\times10^{-4}$ but 12.8 points more success; \cref{app:sweep}). Comparing annealed runs by validation loss is useful; comparing them by validation loss mid-way is not. Third, single-seed gains of more than 5 points did not replicate on new seeds, although the baseline itself was stable across seeds (\cref{sec:finding4}); claims about post-training recipes on LIBERO need several training seeds.

\textbf{Recommendations for evaluating optimizer agents.} Our study suggests four practices that would make such evaluations more informative. (i)~Compare against a tuned baseline, not only against the recipe the agent starts from; a cheap sweep is the relevant alternative for a practitioner. (ii)~Evaluate in the target metric with paired episodes and several training seeds, and report run-level intervals. (iii)~Separate the magnitude from the rest of the program: replaying the agent's final program, rescaled to the baseline's mean learning rate, shows whether the agent's other decisions add anything. (iv)~Fix the decision rules before the runs that test them, and keep development seeds apart from evaluation seeds.

\textbf{Cost.} On our hardware, a fixed-schedule run took about 3.7 hours alone on one A100 GPU. The agent runs we timed took 6.4--7.4 hours on Spatial with a GPU to themselves and about 12 hours when they shared one with other jobs; the agent's own time for its 46--47 decisions was about half an hour per run, and the eleven success probes of an \info{} run on Spatial took about 2.6 hours. The six-point sweep took about 22 GPU-hours, roughly three agent runs. The sweep is not saved by using the agent: without it, the agent ends far below \tuned{}, and with it, the agent adds no replicable gain. Wall-clock times are approximate because the server was shared (\cref{app:cost}).

\section{Limitations}
\label{sec:limitations}

\textbf{Scope.} We study one policy (\pizf{}), one benchmark in simulation (LIBERO), LoRA fine-tuning only and one training length (6,000 updates). Full fine-tuning, real-robot data, other policies and longer runs may behave differently; our argument suggests that the agent would do better in longer runs, where the effect of a decision can show before the next decisions are due.

\textbf{One optimizer agent.} We evaluate one agent-in-the-loop optimizer, OPAL, with its default decision schedule. The agent is Claude Opus 5.5 at high effort, and gpt-6-astra on Goal; the model version was set through the configuration and not verified for each run, and the randomness of the agent is not separated from the training seed. Other agents, prompts or decision schedules may do better. The four additions of \info{} and the two branch variants cover the information we expected to matter most, but not every possible signal.

\textbf{Statistical power.} Most methods were run on one to three seeds per suite (\cref{tab:main}), so run-level intervals are wide; LIBERO-10 is inconclusive, and on Goal we compared only \default{}, \opal{} and \tuned{}. The additions of \info{} were developed on Spatial seed 0 and LIBERO-10 seed 0, whose results are in-sample. Several pooled comparisons were added during writing and are exploratory; we label them where they appear.

\textbf{Measurement.} The validation loss was computed on 256 frames in one code version and on 2,048 frames in the other, so losses are compared only within a version. The number of parallel environments in evaluation changed during the study; re-evaluating the same checkpoints moved the success rate by 0.6--2.2 points. Replays of agent programs differ from the online runs they come from (\cref{sec:finding2}). The tuned baseline was selected on one suite and transferred; we did not sweep each suite, and the selection was not fully blind to success (\cref{sec:setup}).

\section{Conclusion}
\label{sec:conclusion}

We asked whether an optimizer agent in the training loop can replace a learning-rate sweep when post-training a vision-language-action policy. In LoRA fine-tuning of \pizf{} on LIBERO, it did not: the released agent fell 14.8--34.8 points short of a single transferred sweep, more information closed the gap only on Spatial seed 0, one of the seeds it was developed on, and the pooled gap was the learning-rate magnitude. Our diagnosis is that the evidence available during the run mostly points the other way: the validation loss favors a smaller learning rate until late in training, success probes of current weights can reward early annealing, and short branches miss a learning rate that is too low after the first few hundred updates. The agents followed this evidence. Given the magnitude, the agent stayed close to the tuned schedule in the pooled test but added no replicable gain, and was no better than a fixed program. Our results suggest that, in short post-training runs, the learning-rate magnitude is better found by an offline sweep than by an optimizer agent in the loop.

\clearpage
\bibliographystyle{plainnat}
\bibliography{references}

\clearpage
\beginappendix
\crefalias{section}{appendix}
\section{Learning-Rate Sweep}
\label{app:sweep}

% Generated by techreport/data/appendix_tables.py from figures/data/{u6000_episodes,curves}.json -- edit the script.
\begin{table}[h]
\centering
\caption{Learning-rate sweep on Spatial: success rate (\%, 500 episodes) and final validation loss (256 frames, update 6,000) of fixed cosine schedules with different peaks. (a)~The full grid on seed 0, on which \tuned{} was selected by the lowest final validation loss, a rule fixed before the other suites were run. (b)~The four central peaks, repeated on seeds 1 and 2. \default{} was also run on seeds 3 and 4 (41.8\% and 32.4\%).}
\label{tab:sweep}
\small
\begin{tabular}[t]{@{}c@{}}
\begin{tabular}[t]{@{}lcc@{}}
\toprule
 & \multicolumn{2}{c}{Seed 0} \\
\cmidrule(l){2-3}
Peak learning rate & Success & Val.\ loss \\
\midrule
$5\times10^{-5}$ & 21.2 & 0.2211 \\
$10^{-4}$ (\default{}) & 32.2 & 0.2119 \\
$2\times10^{-4}$ & 52.2 & 0.2071 \\
$4\times10^{-4}$ & 64.6 & 0.1995 \\
$8\times10^{-4}$ (\tuned{}) & 71.4 & 0.1986 \\
$1.6\times10^{-3}$ & 65.0 & 0.2075 \\
\bottomrule
\end{tabular}\\[2pt]
\textbf{(a)}~Seed 0, full grid
\end{tabular}\hspace{2.2em}%
\begin{tabular}[t]{@{}c@{}}
\begin{tabular}[t]{@{}lcccc@{}}
\toprule
 & \multicolumn{2}{c}{Seed 1} & \multicolumn{2}{c}{Seed 2} \\
\cmidrule(lr){2-3}\cmidrule(l){4-5}
Peak learning rate & Success & Val.\ loss & Success & Val.\ loss \\
\midrule
$10^{-4}$ (\default{}) & 40.4 & 0.2107 & 36.6 & 0.2106 \\
$2\times10^{-4}$ & 53.4 & 0.2044 & 51.4 & 0.2073 \\
$4\times10^{-4}$ & 71.0 & 0.2034 & 68.6 & 0.2048 \\
$8\times10^{-4}$ (\tuned{}) & 76.2 & 0.2024 & 72.2 & 0.1993 \\
\bottomrule
\end{tabular}\\[2pt]
\textbf{(b)}~Seeds 1 and 2, central peaks
\end{tabular}
\end{table}

\Cref{tab:sweep} lists the fixed cosine schedules run on Spatial. The grid grew in two steps: $8\times10^{-4}$ was added after the rule had selected $4\times10^{-4}$, the upper edge of the first grid, and $1.6\times10^{-3}$ after it selected $8\times10^{-4}$. Before the second extension, we moved the LIBERO-10 baseline from $4\times10^{-4}$ (stopped at update 560) to $8\times10^{-4}$ because of the success rate of the $8\times10^{-4}$ run on Spatial seed 0; the rule applied to the final grid selects the same peak. The selection rule for \tuned{}, the lowest final validation loss on seed 0, picked $8\times10^{-4}$ (0.1986), narrowly ahead of $4\times10^{-4}$ (0.1995); $8\times10^{-4}$ also had the highest success rate on all three seeds. On seeds 1 and 2, the final validation loss orders the four peaks run there exactly as their success rates. On seed 0 it does not order every peak correctly: $1.6\times10^{-3}$ has a slightly higher final loss than $2\times10^{-4}$ (0.2075 against 0.2071) but 12.8 more points of success. Each fixed run took about 3.7 hours on one A100 GPU, so the six-point sweep on seed 0 cost about 22 GPU-hours.

\section{Evaluation Noise}
\label{app:evalnoise}

Evaluation is not exactly reproducible: evaluating the same checkpoint twice on the same 500 initial states changes the outcome of some episodes. We re-evaluated three checkpoints. \tuned{} on Spatial seed 0, re-evaluated with the same protocol, scored 73.6\% against 71.4\% ($+2.2$ points, $p = 0.26$), with 79 of 500 episodes changing outcome. \default{} on Spatial seed 0, re-evaluated with 15 instead of 25 parallel environments, scored 32.8\% against 32.2\% ($+0.6$, $p = 0.87$; 161 episodes changed), and \default{} on Goal with the same change scored 54.2\% against 55.6\% ($-1.4$, $p = 0.62$; 143 episodes changed). We therefore found no measurable effect of the number of parallel environments, and differences of about 2 points between single evaluations are within the noise of the evaluation itself. Single episodes vary more. We re-simulated the first 25 initial states of one task per suite with the final adapters of \tuned{} and \opal{} for \cref{fig:rollouts}: the rerun ended as recorded in 10 to 24 of the 25 episodes of each run, and in only 10 for \tuned{} on Goal.

\section{Per-Task Results on LIBERO-10}
\label{app:l10}

% Generated by techreport/data/appendix_tables.py from figures/data/u6000_episodes.json -- edit the script.
\begin{table}[h]
\centering
\caption{LIBERO-10: successful episodes per task (of 50) after 6,000 updates, total success rate (\%) and success rate without task 7 (\%). Task 7 is in bold. $\dagger$: development seed of \info{}.}
\label{tab:l10tasks}
\small
\setlength{\tabcolsep}{4pt}
\begin{tabular}{@{}lccccccccccccc@{}}
\toprule
Method & Seed & \multicolumn{10}{c}{Task} & Total & Without \\
\cmidrule(lr){3-12}
 & & 0 & 1 & 2 & 3 & 4 & 5 & 6 & 7 & 8 & 9 & & task 7 \\
\midrule
\default{} & 0 & 0 & 0 & 26 & 23 & 2 & 25 & 2 & \textbf{2} & 1 & 4 & 17.0 & 18.4 \\
\opal{} & 0 & 0 & 1 & 18 & 24 & 8 & 27 & 1 & \textbf{3} & 2 & 5 & 17.8 & 19.1 \\
\opal{}, cuts removed (replay) & 0 & 1 & 3 & 21 & 26 & 6 & 34 & 3 & \textbf{4} & 3 & 3 & 20.8 & 22.2 \\
\info{}$^\dagger$ & 0 & 1 & 7 & 23 & 30 & 3 & 31 & 2 & \textbf{4} & 2 & 3 & 21.2 & 22.7 \\
\info{}+Branch (M1) & 0 & 2 & 5 & 24 & 32 & 4 & 35 & 7 & \textbf{7} & 3 & 1 & 24.0 & 25.1 \\
\info{}+Branch (M3) & 0 & 5 & 7 & 32 & 35 & 5 & 32 & 4 & \textbf{8} & 7 & 6 & 28.2 & 29.6 \\
\tstart{} & 0 & 8 & 9 & 26 & 32 & 9 & 34 & 5 & \textbf{12} & 9 & 9 & 30.6 & 31.3 \\
+Fact & 0 & 9 & 16 & 23 & 39 & 19 & 31 & 13 & \textbf{12} & 4 & 9 & 35.0 & 36.2 \\
\replay{} & 0 & 14 & 13 & 29 & 37 & 9 & 33 & 3 & \textbf{10} & 7 & 6 & 32.2 & 33.6 \\
\tuned{} & 0 & 14 & 13 & 25 & 34 & 14 & 40 & 11 & \textbf{28} & 2 & 12 & 38.6 & 36.7 \\
\midrule
\replay{} & 1 & 6 & 14 & 33 & 36 & 9 & 33 & 16 & \textbf{10} & 5 & 6 & 33.6 & 35.1 \\
\tuned{} & 1 & 1 & 20 & 23 & 39 & 13 & 36 & 16 & \textbf{15} & 7 & 10 & 36.0 & 36.7 \\
\bottomrule
\end{tabular}
\end{table}

\Cref{tab:l10tasks} gives the per-task counts behind the LIBERO-10 discussion in \cref{sec:finding4}. Task 7 separates \tuned{} seed 0 (28 of 50) from every other method (at most 12). The second \tuned{} seed scores 15 on task 7 and 1 on task 0, where the first scored 14, so single tasks vary by more than 10 of 50 episodes between training seeds of the same recipe.

\section{Counterfactual Branches}
\label{app:branch}

\textbf{Branch test (S5).} At a chosen update, the training state is saved: the trainable parameters, the state of the agent's optimizer program, the averaged weights of S4 and the random-number state. From this state, several branches of 250 updates are run. At every step of a branch, the agent's update rule is called as in training, and the resulting parameter change is multiplied by the branch's multiple; for Adam- and SGD-type updates this is the same as multiplying every learning rate by that multiple, whatever the program does. All branches use the same batches and the same noise. At the end of each branch, the validation loss of the averaged and of the current weights is measured on the 2,048 validation frames, together with the training loss over the last 50 updates and its peak. The saved state is then restored and training continues; we verified on runs without an agent that the main run stays bit-identical (325 of 325 logged training losses), and that each $\times 1$ branch reproduces the next 250 updates of the main run exactly. The results are shown to the agent through the package's logging interface.

\textbf{Validation on known recipes (C1).} Before giving branches to an agent, we ran them on replays of \default{} and \tuned{} on Spatial seed 0, where the correct direction is known from the sweep (\cref{tab:branch}). The criterion fixed in advance required at least four of the five directional comparisons to be right. The test passed by this criterion with four of five, but one of the four, \default{} at update 3,000, was a tie in practice ($\times 2$ better than $\times 1$ by 0.00002). Branches are reproducible: in two independent runs, the three branches from \default{} at update 500 gave readings identical to six decimals.

\begin{table}[h]
\centering
\caption{Branches from \default{} at update 500 on Spatial seed 0, with multiples up to $\times 8$ (the tuned magnitude). (a)~Without warm-up. (b)~With a warm-up that ramps the multiple linearly over the first 100 updates of each branch. Avg.: validation loss of averaged weights; Cur.: validation loss of current weights; Peak: highest training loss in the branch.}
\label{tab:c1b}
\small
\begin{tabular}[b]{@{}c@{}}
\begin{tabular}{@{}lccc@{}}
\toprule
Multiple & Avg. & Cur. & Peak \\
\midrule
$\times 0.5$ & 0.2943 & 0.2719 & 0.42 \\
$\times 1$ & 0.2904 & 0.2707 & 0.43 \\
$\times 2$ & 0.2871 & 0.2747 & 0.45 \\
$\times 4$ & \textbf{0.2862} & 0.2849 & 0.55 \\
$\times 8$ & 0.4731 & 0.3811 & 1.68 \\
\bottomrule
\end{tabular}\\[2pt]
\textbf{(a)}~No warm-up
\end{tabular}\hspace{3em}%
\begin{tabular}[b]{@{}c@{}}
\begin{tabular}{@{}lccc@{}}
\toprule
Multiple & Avg. & Cur. & Peak \\
\midrule
$\times 1$ & 0.2904 & 0.2707 & 0.43 \\
$\times 2$ & 0.2885 & 0.2800 & 0.44 \\
$\times 4$ & \textbf{0.2867} & 0.2853 & 0.55 \\
$\times 8$ & 1.2733 & 1.2523 & 1.68 \\
\bottomrule
\end{tabular}\\[2pt]
\textbf{(b)}~100-update warm-up
\end{tabular}
\end{table}

\textbf{Larger multiples (C1b, C1c).} \Cref{tab:c1b} extends the branches from \default{} to $\times 8$. The averaged reading improves up to $\times 4$, by only 0.0009 from $\times 2$ to $\times 4$, while the current reading and the training loss get worse from $\times 2$ on. At $\times 8$, which corresponds to the tuned learning rate, the branch diverges, with or without the warm-up. The complete \tuned{} run reaches the same learning rate through its own 500-update warm-up and recovers from training-loss spikes of about 0.5--0.7 during its first 1,000 updates; a branch that switches an existing trajectory to that learning rate does not recover within 250 updates. Short branches therefore cannot show that $\times 8$ is the best choice for the rest of the run.

\textbf{M1.} M1 adds to \info{} the slope and scatter of the averaged reading over the last 1,000 updates (S4b) and one branch test at update 500 with multiples 0.5, 1, 2 and 4, all readings shown. We ran it on LIBERO-10 seed 0 and Spatial seed 1 (\cref{tab:m1m3}). On LIBERO-10, the averaged reading improved monotonically up to $\times 4$; at decision 8 (update 600), the agent doubled all learning rates, choosing the largest multiple that did not worsen the current reading and the training loss, and did not anneal early afterwards. The run reached 24.0\%: 14.6 points below \tuned{} ($p < 10^{-4}$) and 2.8 points above \info{} ($p = 0.14$). On Spatial seed 1, the agent had already raised its learning rates at update 50, and the branches at update 500 favored $\times 1$, with $\times 4$ clearly worse; the agent kept its learning rate and let it decay along the starting cosine. The run reached 52.0\%: 11.0 points below \info{} on the same seed ($p < 10^{-4}$), 24.2 below \tuned{}, and level with the fixed $2\times10^{-4}$ schedule ($-1.4$, $p = 0.61$).

\begin{table}[h]
\centering
\caption{Branch readings at update 500 in the runs of M1 and M3 (validation loss, 2,048 frames). (a)~M1 branched at $\times 0.5$ to $\times 4$ and showed the agent all readings. (b)~M3 added $\times 8$ and showed the agent only the averaged readings.}
\label{tab:m1m3}
\small
\begin{tabular*}{0.8\textwidth}{@{\extracolsep{\fill}}llcccc@{}}
\toprule
Run & Reading & $\times 0.5$ & $\times 1$ & $\times 2$ & $\times 4$ \\
\midrule
LIBERO-10 s0 & averaged & 0.2678 & 0.2640 & 0.2609 & \textbf{0.2591} \\
 & current & 0.2481 & 0.2429 & \textbf{0.2422} & 0.2472 \\
Spatial s1 & averaged & 0.2573 & \textbf{0.2563} & 0.2572 & 0.2796 \\
 & current & \textbf{0.2522} & 0.2546 & 0.2655 & 0.3155 \\
\bottomrule
\end{tabular*}\par\vspace{2pt}
\textbf{(a)}~M1\par\vspace{6pt}
\begin{tabular*}{0.8\textwidth}{@{\extracolsep{\fill}}llccccc@{}}
\toprule
Run & Reading & $\times 0.5$ & $\times 1$ & $\times 2$ & $\times 4$ & $\times 8$ \\
\midrule
LIBERO-10 s0 & averaged (shown) & 0.2648 & 0.2616 & 0.2586 & \textbf{0.2573} & 0.2614 \\
 & current (hidden) & 0.2465 & 0.2431 & \textbf{0.2400} & 0.2462 & 0.2579 \\
\bottomrule
\end{tabular*}\par\vspace{2pt}
\textbf{(b)}~M3
\end{table}

\textbf{M3.} M3 removes from the branch results everything except the averaged readings, because the current readings and the training loss of larger multiples carry more update noise, and adds the multiple $\times 8$. On LIBERO-10 seed 0, the averaged reading was best at $\times 4$, and $\times 8$ did not diverge. At decision 8, the agent multiplied all learning rates by 3 over updates 600--700, reasoning that the short-horizon optimum lay between $\times 2$ and $\times 4$ and that short tests are biased toward small learning rates, which is the inference S3 invites. This passed the gate fixed in advance (a LoRA peak at least three times its value at the branch). Its LoRA peaks after update 700 were $3$--$6\times10^{-4}$, below the tuned $8\times10^{-4}$, and followed a cosine decay from there. The run reached 28.2\%: below the 30\% required in advance, 10.4 points below \tuned{} ($p < 10^{-4}$), and above \info{} ($+7.0$, $p = 1.9\times10^{-4}$) and M1 ($+4.2$, $p = 0.046$). By the rule fixed beforehand, the follow-up run of M3 on Spatial seed 1 was not started.

\section{Program Ablations}
\label{app:ablation}

\textbf{Definitions.} The ablations in \cref{tab:ablation} replay, without an agent, the final program of the \opal{} run that started from a $4\times10^{-4}$ cosine schedule on Spatial seed 0, with these cumulative changes: (A0) none; (A1) the three mid-run reductions of the LoRA learning rates removed; (A2) in addition, the cap and multiplier with which the program lowered the learning rate of the action heads set back to 1; (A3) in addition, the weight averaging that the program applied late in training switched off. Everything else in the program, including its adaptive clipping and its short warm-up, is unchanged.

\textbf{Further comparisons.} With the cuts removed and the action heads restored (A2), the program scored 68.8\%: 4.2 points above the fixed $4\times10^{-4}$ schedule ($p = 0.053$) and 2.6 points below \tuned{} ($p = 0.28$). The agent's other choices were thus not harmful once its cuts were undone. Started from a $2\times10^{-4}$ schedule, \opal{} ended level with the fixed $2\times10^{-4}$ schedule ($52.0\%$ against $52.2\%$); started from $4\times10^{-4}$, it ended 12.0 points below the fixed $4\times10^{-4}$ schedule. Removing the three cuts of the original \opal{} program on LIBERO-10 raised success from 17.8\% to 20.8\% ($p = 0.096$). In a development run of \info{} on Spatial seed 0 with S1--S3 only, removing the cut of the action-head learning rate at decision 15 changed success from 58.6\% to 59.6\% ($p = 0.68$). Unlike A1--A3, these two comparisons are against the online run, not against an unchanged replay, so they include the replay difference described next.

\textbf{Replays of unscaled programs.} The final programs of the three Spatial \opal{} runs, replayed from update 0 without the agent, scored 10.2 ($p < 10^{-4}$), 4.8 ($p = 0.055$) and 1.8 ($p = 0.42$) points below their online runs; together with A0 ($-0.4$, $p = 0.92$), this is the replay difference discussed in \cref{sec:finding2}.

\section{Interrupted Runs}
\label{app:interrupted}

\textbf{\info{} on Goal.} On Goal, the agent is gpt-6-astra through the package's Codex backend. In the first attempt, the agent was lost at decision 12 (update 1,000): Codex compacted the conversation at about 155,000 tokens of context, after which every later decision of the backend failed. We enlarged the Codex context window through its configuration file, outside the package, and restarted the run from update 0. The second attempt lost the agent at decision 34 of 46 (update 4,200): Codex's estimate of the context size includes earlier reasoning content (about 784,000 tokens estimated for a conversation of about 380,000), and its compaction threshold cannot be set above about 785,000 tokens. With the additional reports of \info{} and the longer reasoning they prompt, a complete run would need about 1.06 million tokens. The run had an agent for only its first 70\% and is not reported as a result. \opal{} on Goal, which needed about 660,000 tokens, ran to completion with the enlarged window.

\section{Approximate Cost}
\label{app:cost}

\begin{table}[h]
\centering
\caption{Decisions, agent time and wall-clock time of five agent runs. Wall-clock times are approximate: the server was shared, and runs that shared a GPU with other jobs (marked $^\ast$) took longer. A fixed-schedule run took about 3.7 hours alone on one A100 GPU.}
\label{tab:cost}
\small
\begin{tabular}{@{}lccc@{}}
\toprule
Run & Decisions & Agent time (h) & Wall-clock (h) \\
\midrule
\opal{}, Spatial s0 & 46 & 0.56 & 7.4 \\
\info{} development run (S1--S3), Spatial s0 & 46 & 0.45 & 6.4 \\
\info{}, Spatial s0 & 46 & 0.53 & 12.5$^\ast$ \\
\opal{}, LIBERO-10 s0 & 47 & 0.60 & 12.3$^\ast$ \\
\info{}, LIBERO-10 s0 & 46 & 0.46 & 12.0$^\ast$ \\
\bottomrule
\end{tabular}
\end{table}

The eleven success probes of an \info{} run on Spatial took about 2.6 hours in total. The agent's own time is about half an hour per run; we did not break down the rest of the difference to a fixed run (validation and checkpointing around decisions, probes, sharing of GPUs).

\section{Text Given to the Agent}
\label{app:prompts}

Besides the base task description of the package, \info{} gives the agent the following facts (S3, S4), verbatim. Neither contains a result of this study.

\textbf{S3.}
\begin{quote}\small
Two general facts. (1) Short-horizon bias (Wu et al., ICLR 2018): lowering the learning rate in the middle of training usually lowers the training and validation loss within a few hundred updates, because the updates become less noisy; that immediate drop does not show that the loss or the success rate after the last update will be better, since a run that keeps a higher learning rate for longer can still end lower once its learning rate is annealed. Readings taken soon after a learning-rate change therefore say little about that change's effect on the final result. This holds for success rates measured during training as well as for losses. Likewise, a loss that stalls at a fixed learning rate and then drops right after a cut is the usual pattern whether or not the cut improves the final result: with a constant learning rate followed by a final decay, the loss improves only slowly during the constant phase and drops sharply during the decay, and such runs end about as well as cosine schedules (H\"agele et al., NeurIPS 2024). (2) \texttt{action\_heads} are the only trained parameters that act directly on the action chunk and the flow-matching time: \texttt{action\_in\_proj} maps the noisy action chunk into the action expert, \texttt{action\_out\_proj} maps the expert's output to the predicted flow, and \texttt{time\_mlp\_in} and \texttt{time\_mlp\_out} embed the time; like the rest of the model they come from pretraining on other robots.
\end{quote}

\textbf{S4.}
\begin{quote}\small
Also measured at every validation, and shown as \texttt{avg\_val\_loss}: the validation loss, on the same frames with the same noise, of an exponential moving average of the trained parameters (time constant 250 updates, started from the initial parameters at update 0); it is only measured, the training never uses it. Averaging removes much of the noise of the updates, so this reading is closer to the loss the run would reach if its learning rate were annealed now (averaged iterates can stand in for a decaying schedule: Defazio et al., NeurIPS 2024); it lags the current parameters by about 250 updates, so it reads higher than the validation loss while that still falls fast.
\end{quote}

\textbf{+Fact.} The +Fact run appends one sentence to S3, the only text given to any agent that comes from this study:
\begin{quote}\small
One more fact, about this run's starting optimizer: its settings (AdamW with one peak learning rate of 8e-4 for every trained parameter, the \texttt{action\_heads} included, a linear warmup over the first 500 updates, then a cosine decay to 0.1 of the peak at the last update) were chosen by a sweep of that single peak on LIBERO-Spatial (seed 0), with the same model, LoRA setup, batch size and number of updates as this run: of 5e-5, 1e-4, 2e-4, 4e-4, 8e-4 and 1.6e-3, the peak 8e-4 gave the highest success rate after the last update.
\end{quote}

S1 and S2 are reported as measurements through the package's logging interface, with a description of what was measured; S4b and the branch results of M1 and M3 are reported in the same way, with a description of the procedure in \cref{app:branch}. None of these descriptions prescribes a learning rate.

\end{document}